\documentclass{article} % For LaTeX2e
\usepackage{iclr2027_conference,times}

\usepackage{amsmath,amsfonts,bm}

\def\eqref#1{equation~\ref{#1}}
\def\1{\bm{1}}

\DeclareMathAlphabet{\mathsfit}{\encodingdefault}{\sfdefault}{m}{sl}
\SetMathAlphabet{\mathsfit}{bold}{\encodingdefault}{\sfdefault}{bx}{n}

\usepackage{hyperref}
\usepackage{url}

\usepackage{tabularx}
\usepackage{amsmath}
\usepackage{tcolorbox}
\usepackage{xcolor}

\usepackage{booktabs}      % \toprule, \midrule, \bottomrule, \cmidrule
\usepackage{multirow}      % \multirow
\usepackage{makecell}      % \makecell
\usepackage{graphicx}      % \resizebox
\usepackage[table]{xcolor} % \rowcolor{blue!10}
\usepackage{natbib}        % \citeyearpar

\usepackage{algorithm}
\usepackage{algorithmic}

\newcommand{\hlred}[1]{\mathpalette\hlredaux{#1}}
\newcommand{\hlredaux}[2]{%
    \begingroup
    \setlength{\fboxsep}{1pt}%
    \colorbox{red!15}{$#1#2$}%
    \endgroup
}

\newcommand{\hlblue}[1]{\mathpalette\hlblueaux{#1}}
\newcommand{\hlblueaux}[2]{%
    \begingroup
    \setlength{\fboxsep}{1pt}%
    \colorbox{cyan!12}{$#1#2$}%
    \endgroup
}

\newtcolorbox{blockquote}{
  colback=gray!5,        % 背景颜色（浅灰）
  colframe=gray!60,      % 左侧边框颜色
  arc=0mm,               % 直角
  boxrule=0pt,           % 去掉上下右的边框
  leftrule=3pt,          % 设置左侧竖线宽度
  top=3pt, bottom=3pt, left=10pt, right=10pt, % 内部边距
  fontupper=\itshape     % 设置内部文字斜体（可选）
}

\usepackage{amsthm}
\usepackage{amsmath}
\usepackage{wrapfig}
\usepackage{graphicx}
\usepackage{array}
\usepackage{multirow}
\usepackage{float}
\usepackage{caption}

\theoremstyle{plain}
\newtheorem{theorem}{Theorem}[section]
\newtheorem{proposition}[theorem]{Proposition}
\newtheorem{lemma}[theorem]{Lemma}
\newtheorem{corollary}[theorem]{Corollary}
\theoremstyle{definition}

\newtheorem{assumption}[theorem]{Assumption}
\theoremstyle{remark}

\usepackage{xcolor}
\definecolor{ISPOOrange}{RGB}{210,95,20}
\definecolor{ISPOBlue}{RGB}{50,105,180}

\usepackage{tocloft}

\title{ISPO: Correcting Policy-Induced Value Lag in PPO via Importance-Sampled Policy Shifts}

\author{%
  Yichen Luo\textsuperscript{1},
  Dongxiao Hu\textsuperscript{2},
  Sichao Liu\textsuperscript{1},
  Ming Xiao\textsuperscript{1,$\star$},
  Zhibo Pang\textsuperscript{3} \\
  \textsuperscript{1}KTH Royal Institute of Technology, Stockholm, Sweden \\
  \textsuperscript{2}Academy of AIAT, Xi'an Jiaotong-Liverpool University, Suzhou, China \\
  \textsuperscript{3}School of Advanced Manufacturing and Robotics, Peking University, Beijing, China \\
  \texttt{\{yichenlu,sicliu,mingx\}@kth.se}, \texttt{Dongxiao.Hu22@student.xjtlu.edu.cn},\\
  \texttt{zhibo.pang@pku.edu.cn}
}

\iclrfinalcopy % Uncomment for camera-ready version, but NOT for submission.
\begin{document}

\maketitle

\begin{abstract}
On-policy actor–critic RL, represented by PPO, trains the critic on rollouts from the policy it just replaced. After each actor update, the true value function moves while the critic still fits the previous one, leaving a \textbf{policy-induced value lag}. Our analysis shows that even a small policy update can induce substantial value lag, which can affect the advantage estimates used in subsequent actor updates. The lag is bounded by the product of the effective horizon, action-wise residual dispersion, and policy-update size, with long-horizon, action-sensitive control as the worst case. Prior work addresses this through trajectory-level reweighting (Retrace, V-trace), which compounds importance-ratio variance, or policy-conditioned values (PeVFA), which add parameters and training costs. We argue neither is necessary: PPO constrains policy updates, making the value shift nearly first-order and estimable directly from the existing rollout. Motivated by this, we propose \textbf{I}mportance-\textbf{S}ampled \textbf{P}olicy-Shift \textbf{O}ptimization (\textbf{ISPO}). We construct a \textbf{PINN-style evaluation residual} per transition based on the policy evaluation PDE, and reweight it with a \textbf{single-step importance ratio}, avoiding cumulative off-policy weights on the whole trajectory. The resulting shift corrects the critic target after each actor update toward the updated policy's value function. We evaluate ISPO on an analytic LQR system, standard MuJoCo benchmarks, and an embodied manipulation task. Experiments show that ISPO achieves higher final return while adding no environment interaction, no learnable parameters, and no cumulative importance weights, improving return by about $10\%$ to $100\%$ over vanilla PPO and matching or exceeding other baselines. \href{https://github.com/YichenLuo-0/ISPO}{Here is the Project Page}
\end{abstract}

\addtocontents{toc}{\protect\setcounter{tocdepth}{-1}}

\section{Introduction}

\begin{figure}[h]
	\centering
        \begin{tabular}{@{}cc@{}}
            \includegraphics[width=0.48\linewidth, trim=140 105 80 105, clip]{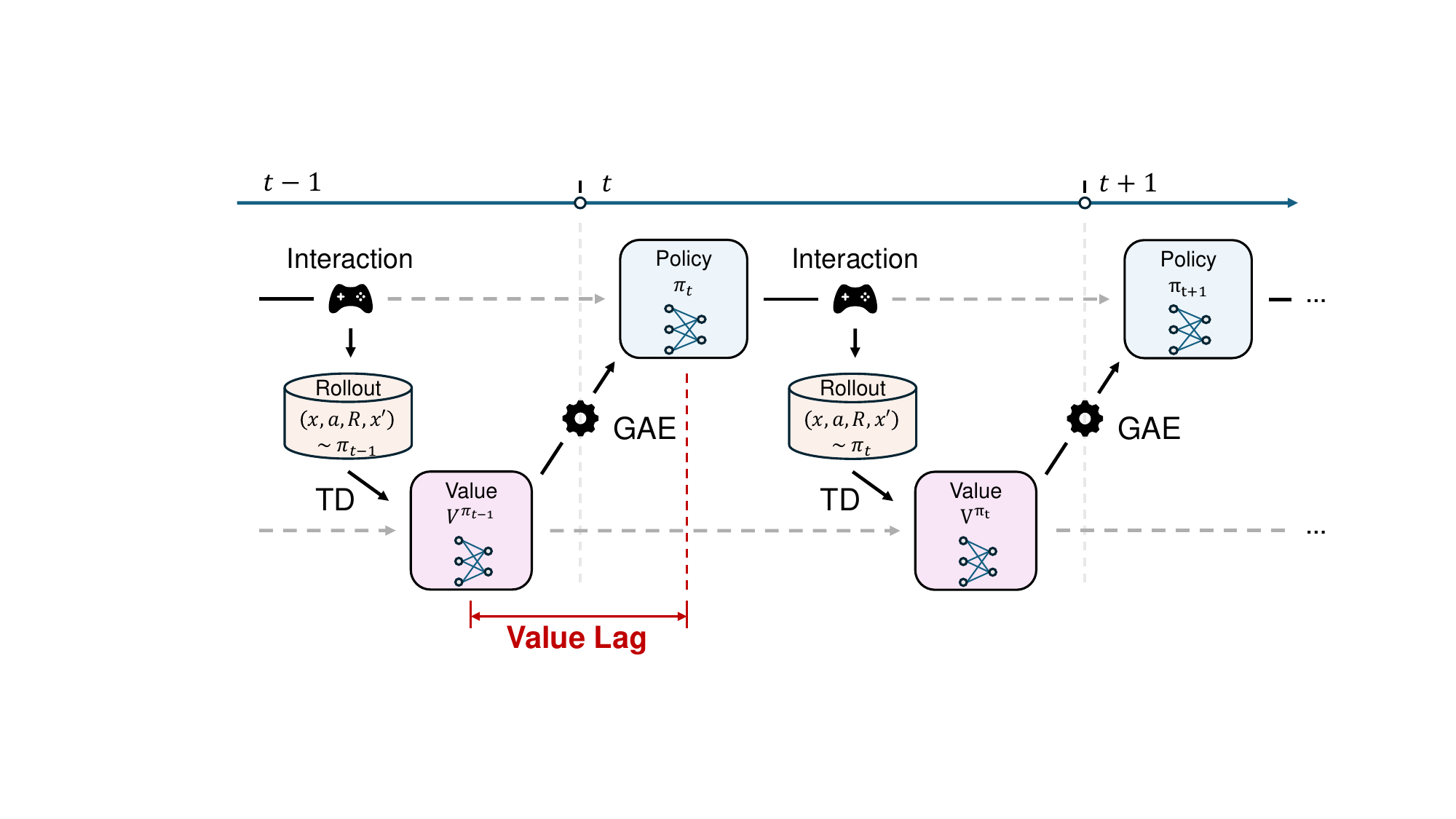} &
            \includegraphics[width=0.48\linewidth, trim=140 105 80 105, clip]{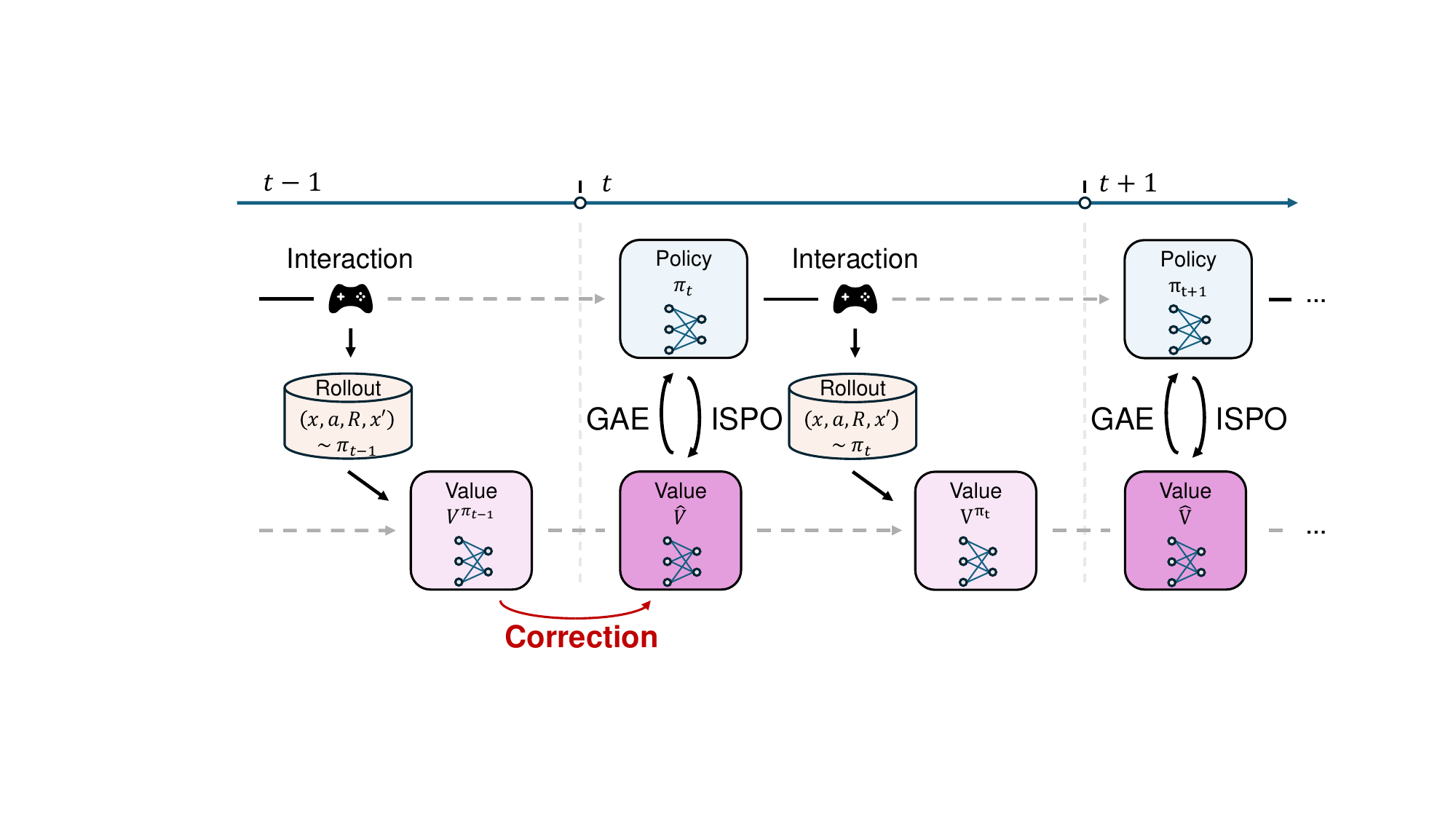} \\[1mm]

            \makebox[0.45\linewidth]{\footnotesize (a) \textbf{Standard on-policy RL}} & \makebox[0.45\linewidth]{\footnotesize (b) \textbf{ISPO (Ours)}}\\[-0.5ex]
        \end{tabular}
	\caption{\textbf{Standard on-policy RL vs. our ISPO}. \textit{(a)} On-policy RL uses critic $V_\phi$ to optimize $\pi_t$, while $V_\phi$ itself fits rollouts from $\pi_{t-1}$. \textit{(b)} ISPO directly utilizes the policy evaluation PDE to perform advance estimation of $V^\pi$, without re-interacting with the environment.}
	\label{fig:1}
\end{figure}

Deep Reinforcement Learning (RL) has been widely applied across various fields, driving remarkable advances. Among these methods, on-policy RL, particularly Proximal Policy Optimization (PPO)~\citep{schulman2017proximal}, has shown significant advantages in robustness and convergence, notably reducing the difficulty of parameter tuning and reward function design in high-dimensional state spaces. As RL is applied to increasingly challenging tasks, such as LLM post-training~\citep{ziegler2019fine,ouyang2022training,shao2024deepseekmath} and embodied AI fine-tuning~\citep{zhang2025reinbot,li2026simplevlarl}, these methods are becoming increasingly important.

However, exploring the state space and finding optimal policies remains non-trivial, especially in large-scale, complex tasks. For on-policy RL, a primary challenge is value-function lag, as discussed~\citep{Borkar1997,tang2022pevfa}. Specifically, continuous updates of the actor $\pi_t$ cause the true value function $V^{\pi_t}$ to shift, while the critic still fits rollouts from $\pi_{t-1}$, as shown in Figure~\ref{fig:1}~\textit{(a)}, which introduces bias into policy updates and slows down actor convergence. PPO employs Importance Sampling (IS) for Generalized Advantage Estimation (GAE), which partially alleviates this issue. However, this estimation assumes that the new and old policies do not diverge significantly in their value. When the value is sensitive to policy changes, this correction can introduce considerable instability. PPO consequently clips updates, although this slows convergence in complex scenarios such as long-horizon embodied RL with precise operations.

A more straightforward idea is to directly adjust the critic toward $V^{\pi_t}$ rather than $V^{\pi_{t-1}}$. In recent years, several studies have explored this direction, such as applying the off-policy trajectory correction methods~\citep{NIPS2016_c3992e9a,pmlr-v80-espeholt18a,luo2020impact}, conditioning value functions on policy representations~\citep{faccio2021parameter,tang2022pevfa,bohlinger2025scaling}, modeling value-improvement paths across historical policies~\citep{dabney2021value}, or modifying actor-critic optimization to improve value tracking~\citep{wang2025improving}. However, these methods either require learning additional information or are restricted to specific application domains. This motivates the problem studied in this work:

\begin{blockquote}
How can one directly use trajectories rolled out by $\pi_{t-1}$ to obtain a correction of $V_\phi$ toward $V^{\pi_{t}}$ rather than $V^{\pi_{t-1}}$, without additional rollout or learnable parameters?
\end{blockquote}

We formulate the value function as a policy-evaluation equation and interpret policy-induced value lag through the lens of Partial Differential Equation (PDE) solving. We analyze the potential effects of the intrinsic update mechanism in on-policy RL. Based on this perspective, we propose \textbf{I}mportance-\textbf{S}ampled \textbf{P}olicy-Shift \textbf{O}ptimization (\textbf{ISPO}), a plug-and-play enhancement to PPO. Specifically, we add a first-order local correction term to the critic loss using a Physics-Informed Neural Network (PINN)-style residual~\citep{RAISSI2019686} derived from the policy evaluation PDE. With IS, the critic directly approximates $V^{\pi_t}$ of the current policy $\pi_t$ rather than $V^{\pi_{t-1}}$ of the previous policy, as shown in Figure~\ref{fig:1}~\textit{(b)}. Unlike other off-policy correction methods that apply IS directly to global trajectories, ISPO mitigates accumulated importance weights in multi-step returns and reduces estimation variance from trajectory sampling. Our contributions are summarized as:

\begin{enumerate}
    \item We rethink policy update-induced value lag through the policy evaluation PDE, showing how horizon, residual dispersion, and policy shift govern its magnitude, how policy sensitivity affects its gradient, and how it affects long-horizon complex tasks.
    \item We apply a first-order value shift estimator using local IS, avoiding full trajectory reweighting while estimating the correction directly from existing rollouts.
    \item We integrate this correction into PPO to steer the critic toward $V^{\pi_t}$ rather than $V^{\pi_{t-1}}$, without additional environment interaction or learnable parameters.
\end{enumerate}

Experiments across standard MuJoCo benchmarks and complex embodied manipulation tasks demonstrate the proposed method's competitive gains in complex scenarios.

\section{Related Work}

\subsection{Critic Bias Analysis for On-Policy RL}

In the actor–critic paradigm, the bias between an evolving policy and its value estimate is widely discussed. Traditionally, this issue is mitigated by updating the critic faster than the actor~\citep{Borkar1997}. Recent studies have analyzed policy optimization via Taylor expansion~\citep{pmlr-v119-tang20d}, and critic tracking under Markovian sampling and policy drift across various configurations \citep{chen2023finite,chen2024global,chen2025continuous,kumar2025convergence,chen2026deep}.~\citet{zorba2026convergence} further relates critic error to value-function drift and timescale separation, while~\citet{gaur2024closing} bounds the last-iterate optimality gap of actor–critic by the critic estimation error. Collectively, these studies show that the critic must track a moving, policy-dependent value target, and that insufficient tracking can impair actor updates and convergence. Nevertheless, they mainly focus on critic training errors, with limited analysis of mechanisms inherent to on-policy RL.

Another line of prior work mitigates critic lag by improving value estimation or learning values across policies, particularly for policy-gradient and PPO convergence. These include modeling value-improvement paths~\citep{dabney2021value}, conditioning values on policy representations~\citep{faccio2021parameter,tang2022pevfa}, accelerating critic tracking with extra value updates~\citep{pmlr-v139-cobbe21a,wang2025improving}, and learning relative value differences for PPO~\citep{hoftmann2026relative}. These methods improve value tracking through additional optimization or alternative representations, whereas we directly correct the value estimate from the existing rollout without an explicit policy-conditioned model. Off-policy methods such as Retrace~\citep{NIPS2016_c3992e9a}, V-trace~\citep{pmlr-v80-espeholt18a}, and IMPACT~\citep{luo2020impact} avoid full-trajectory ratio variance by truncating per-step importance weights, but still reweight multi-step returns through products of truncated ratios to estimate target-policy values from off-policy data.

\subsection{Physics-Informed Regularization of Value Function}

Some studies have framed RL as optimal control problems and characterized it through Hamilton–Jacobi–Bellman (HJB) equations. Early work established the continuous-time HJB and viscosity-solution foundations of value learning~\citep{doya2000reinforcement,munos2000study}, while subsequent studies derived HJB-based formulations for policy evaluation, actor–critic learning, exploration, action-value functions, and return distributions~\citep{wang2020reinforcement,kim2020hamilton,jia2022policy_evaluation,jia2022policy_gradient,wiltzer2022distributional}. Other works connect HJ reachability with RL by constructing specialized Bellman objectives for safety, reach-avoid, and multi-objective control tasks~\citep{fisac2019bridging,hsu2021safety,so2024solving,sharpless2026dual}. These works demonstrate that optimal control theory provides a general framework for interpreting RL objectives and algorithms.

A complementary line of work directly incorporates the HJB equation or its variants into RL objectives as critic residual constraints~\citep{mukherjee2023bridging}, extending this idea to offline RL with local first-order dynamics~\citep{pmlr-v235-lien24a} and goal-conditioned learning with Eikonal constraints~\citep{NEURIPS2025_c92373e1,giammarino2026goal}. Combined with PINNs, these methods inject optimal-control priors into value learning to improve critic Out-Of-Distribution (OOD) generalization. In contrast, we use the PDE residual to construct an importance-sampled value correction for mitigating value-function lag using only single-step importance ratios.

\section{Preliminaries}
\label{sec:pre}

We introduce the PPO formulation and the continuous-time policy-evaluation PDE used in our analysis. Consider a Markov Decision Process (MDP) with state $x\in\mathcal X$, action $a\in\mathcal A$, and discount factor $\gamma$. Let $\pi_\theta(a\mid x)$ denote the stochastic policy, and $V_\phi(x)$ denote the expected discounted return from state $x$ under policy $\pi_\theta$. PPO updates the policy using trajectories collected by the old policy $\pi_{\theta_{\mathrm{old}}}$. At each MDP step $s$, define the probability ratio
\begin{equation}
    \rho_s(\theta)=
    \frac{\pi_{\theta}(a_s\mid x_s)}
    {\pi_{\theta_{\mathrm{old}}}(a_s\mid x_s)},
    \label{eq:ppo_ratio}
\end{equation}
where $(x_s,a_s)$ denotes the state-action pair. PPO maximizes the clipped surrogate objective
\begin{equation}
    \mathcal L_{\rm PPO}(\theta)
    =
    \mathbb E_s\left[
    \min\left(
    \rho_s(\theta)\hat A_s,
    \operatorname{clip}(\rho_s(\theta),1-\epsilon,1+\epsilon)\hat A_s
    \right)
    \right],
\end{equation}
where $\hat A_s$ is the estimated advantage and $\epsilon>0$ controls the policy update size. Meanwhile, a critic $V_\phi$ parameterized by $\phi$ is trained to approximate the value function of the policy, which is trained by
\begin{equation}
    \mathcal L_{\mathrm{TD}}(\phi)
    =
    \frac{1}{2}
    \mathbb E_{x_s\sim\mathcal D_{t-1}}
    \left[
    \left(
    V_\phi(x_s)
    -
    \operatorname{sg}
    \left[
    \hat A_s+V_{\phi_{\mathrm{old}}}(x_s)
    \right]
    \right)^2
    \right],
    \label{eq:td_loss}
\end{equation}
where $\operatorname{sg}[\cdot]$ denotes the stop-gradient operator.

Prior work has shown that Temporal Difference (TD) admits an HJB equation in the continuous-time limit~\citep{doya2000reinforcement,munos2000study}. Assume that the underlying physical system is modeled as a continuous-time deterministic flow with a differentiable value function. Consider a discount rate $\beta>0$ related to the discrete-time discount factor $\gamma$ through $\gamma=e^{-\beta \bar{s}}$, where $\bar{s}$ denotes the time interval between two consecutive MDP steps. The optimal value $V^\star$ satisfies the HJB equation
\begin{equation}
    \beta V^\star(x)
    =
    \max_{a\in\mathcal A}
    \left[
    r(x,a)
    +
    \nabla V^\star(x)^\top f(x,a)
    \right],
\end{equation}
where $r(x,a)$ is the instantaneous reward rate, and $f(x, a)$ represents the system dynamics. For on-policy methods, the value function corresponds to a specific policy rather than the globally optimal action, and the HJB equation reduces to the corresponding policy evaluation PDE
\begin{equation}
    \beta V^\pi(x)
    =
    \mathbb E_{a\sim\pi(\cdot\mid x)}
    \left[
    r(x,a)
    +
    \nabla V^\pi(x)^\top f(x,a)
    \right],
    \label{eq:policy_evaluation}
\end{equation}
where $V^\pi$ denotes the value function under a given policy $\pi$. Therefore, this equation provides a continuous-time characterization of the target value function approximated by the PPO critic.

\section{Theoretical Analysis}
\label{sec:anal}

In this section, we characterize the value-function lag induced by policy updates. Prior works~\citep{gaur2024closing,zorba2026convergence} study value lag caused by approximation error when the critic is underconverged, which differs from our setting. Here, we assume that the critic $V_\phi$ accurately represents the ideal value function $V^\pi$ of policy $\pi$, thereby isolating the policy-update-induced effect. All mathematical proofs of the lemmas and propositions in this section are provided in Appendix~\ref{sec:theoretical_proofs}.

\subsection{Understanding Value Lag by Policy Evaluation PDE}

We first quantify the policy lag from the perspective of the policy evaluation PDE. At each training step $t$ (distinct from the previous MDP step $s$), consider the current learned policy $\pi_t$ and the behavior policy $\pi_{t-1}$ used to collect the rollout. We define the policy-induced value shift as
\begin{equation}
    \Delta_t(x)
    :=
    V^{\pi_t}(x)
    -
    V^{\pi_{t-1}}(x).
\label{eq:value_shift}
\end{equation}
This quantity measures how far the target value function moves after updating the policy from $\pi_{t-1}$ to $\pi_t$. Substitute this equation into Equation~\ref{eq:policy_evaluation} in Section~\ref{sec:pre}:
\begin{equation}
\begin{aligned}
    \beta
    \left(
        V^{\pi_{t-1}}(x)+\Delta_t(x)
    \right)
    &=
    \mathbb E_{a\sim\pi_t(\cdot\mid x)}
    \left[
        r(x,a)
        +
        \nabla
        \left(
            V^{\pi_{t-1}}(x)+\Delta_t(x)
        \right)^\top
        f(x,a)
    \right]\\
    &=
    \mathbb E_{a\sim\pi_t(\cdot\mid x)}
    \left[
        r(x,a)
        +\nabla V^{\pi_{t-1}}(x)^\top f(x,a)
        +\nabla\Delta_t(x)^\top f(x,a)
    \right],
\end{aligned}
\end{equation}
and rearranging the terms gives
\begin{equation}
    \beta\Delta_t(x)
    =
    \mathbb E_{a\sim\pi_t(\cdot\mid x)}
    \left[
        \nabla\Delta_t(x)^\top f(x,a)
    \right]+g_t(x),
\label{eq:lag_pde}
\end{equation}
where we write the source term as
\begin{equation}
    g_t(x)
    :=
    \mathbb E_{a\sim\hlred{\pi_t(\cdot\mid x)}}
    \left[
        r(x,a)
        +
        \nabla V^{\hlred{\pi_{t-1}}}(x)^\top f(x,a)
        -
        \beta V^{\hlred{\pi_{t-1}}}(x)
    \right].
\label{eq:source}
\end{equation}
This indicates that the policy-induced value shift itself also satisfies a PDE similar to Equation~\ref{eq:policy_evaluation}. Notably, its source term $g_t$ is determined by evaluating the old value function $V^{\pi_{t-1}}$ under the new policy $\pi_t$. Therefore, it measures the value mismatch caused by policy change; if $\pi_t=\pi_{t-1}$, then $g_t(x)=0$ by Equation~\ref{eq:policy_evaluation}. For further analysis, we write the policy evaluation residual as
\begin{equation}
    \delta_{t-1}(x,a)
    :=
    r(x,a)
    +
    \nabla V^{\pi_{t-1}}(x)^\top f(x,a)
    -
    \beta V^{\pi_{t-1}}(x),
\label{eq:action_residual}
\end{equation}
and from Equation~\ref{eq:ppo_ratio}, let
\begin{equation}
    \rho_t(x,a):=\frac{\pi_t(a\mid x)}{\pi_{t-1}(a\mid x)}.
\label{eq:policy_ratio}
\end{equation}
Then we establish the following lemma:

\begin{lemma}[Policy Update Induces Local Evaluation Mismatch]
\label{prop:policy_drift}
Assume that $\pi_t(\cdot\mid x)$ is absolutely continuous with respect to $\pi_{t-1}(\cdot\mid x)$, and that $\delta_{t-1}(x,a)$ and $\rho_t(x,a)$ have finite second moments under $\pi_{t-1}(\cdot\mid x)$. Then
\begin{equation}
    g_t(x)
    =
    \operatorname{Cov}_{a\sim\pi_{t-1}(\cdot\mid x)}
    \left(
        \rho_t(x,a),
        \delta_{t-1}(x,a)
    \right),
\label{eq:source_covariance}
\end{equation}
That is, the source term in Equation~\ref{eq:lag_pde} is determined by the interaction between the action-wise residual and the policy update.
\end{lemma}

Equation~\ref{eq:source_covariance} interprets how the actor update changes the target value function. If the actor increases the probability of actions with positive $\delta_{t-1}$ and decreases the probability of actions with negative $\delta_{t-1}$, the covariance becomes positive, and hence $g_t>0$. Therefore, even when $V^{\pi_{t-1}}$ exactly satisfies the evaluation equation of the old policy, changing the policy generally makes the same value function inconsistent with the evaluation equation of the new policy.

\subsection{From Local Evaluation Mismatch to Value Lag}
\label{sec:lagq}

We further analyze how the value mismatch $g_t$ specifically affects $\Delta_t$. Based on Equation~\ref{eq:lag_pde}, we assume that the value mismatch $g_t$ remains bounded and that the value shift $\Delta_t$ becomes negligible as time approaches infinity. Then, we have a continuous-time version of the classic performance difference lemma~\citep{kakade2002approximately}:

\begin{lemma}[Continuous-Time Performance Difference]
\label{lem:lag_representation}
For $\beta>0$, assume sufficient regularity, discounted source integrability, and $e^{-\beta T}\mathbb E_{\pi_t}[\Delta_t(x_T)\mid x_0=x]\to0$ as $T\to\infty$. Then
\begin{equation}
    \Delta_t(x)
    =
    \mathbb E_{\pi_t}
    \left[
        \left.
        \int_0^\infty
        e^{-\beta \tau}
        g_t(x_\tau)
        \,d\tau
        \right|
        x_0=x
    \right],
\label{eq:lag_representation}
\end{equation}
where $\tau$ denotes continuous time, and $x_\tau$ denotes the state reached at time $\tau$ under policy $\pi_t$.
\end{lemma}

Lemma~\ref{lem:lag_representation} provides two interpretations, as shown in Figure~\ref{fig:fail}:

\begin{wrapfigure}{r}{0.6\textwidth}
    \vspace{-10pt}
    \centering
    \includegraphics[width=\linewidth, trim=180 145 60 175, clip]{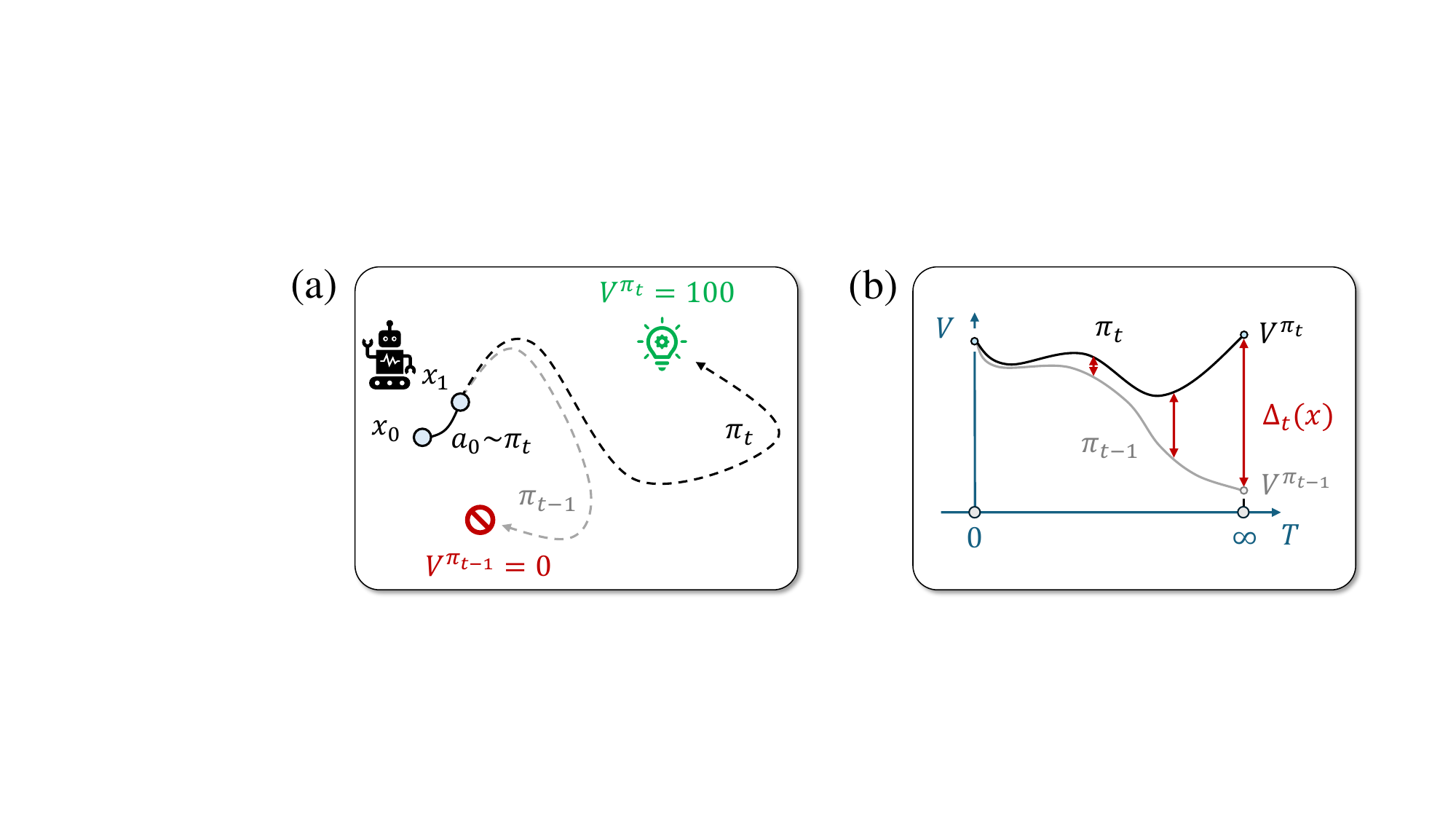}
    \vspace{-15pt}
    \caption{\textbf{Two interpretations} of Equation~\ref{eq:lag_representation}.}
    \vspace{-10pt}
    \label{fig:fail}
\end{wrapfigure}

\textbf{\textit{(a)} Systematic Underestimation.}
By Lemma~\ref{prop:policy_drift}, if $g_t(x)\geq0$ over reachable states, then $\Delta_t(x)\geq0$. Thus, when policy updates favor actions with positive residuals, the old value function systematically underestimates the current policy’s value.

\textbf{\textit{(b)} Long-Horizon Accumulation.}
The value shift at $x$ depends on both local and future source terms along reachable trajectories. Hence, even small local mismatches can accumulate over a long horizon and produce substantial estimation error.

%Together, these results reveal a two-stage mechanism behind critic lag in on-policy RL. The actor update first reweights the action-wise evaluation residuals of $V^{\pi_{t-1}}$, creating a local mismatch $g_t$. This mismatch then propagates along future trajectories and accumulates into the global value shift $\Delta_t$. More importantly, this systematic underestimation and global shift, in turn, cause errors for GAE and delay policy updates.

\subsection{Magnitude and Gradient of Policy-Induced Value Lag}
\label{sec:4.3}

We now identify the factors governing value lag and distinguish their effects on its state gradient.

\begin{proposition}[Magnitude Bound of Value Lag]
\label{prop:value_shift_bound}
Under the conditions of Lemmas \ref{prop:policy_drift} and \ref{lem:lag_representation},
\begin{equation}
    \|\Delta_t\|_\infty
    \leq
    \underbrace{
        \frac{1}{\beta}
        \vphantom{
            \operatorname{Std}_{a\sim\pi_{t-1}(\cdot\mid x)}
            [\delta_{t-1}(x,a)]
            \sqrt{
                \chi^2
                \left(
                    \pi_t(\cdot\mid x)
                    \|
                    \pi_{t-1}(\cdot\mid x)
                \right)
            }
        }
    }_{\text{horizon}}
    \sup_x
    \Big\{
        \smash[b]{
        \underbrace{
            \operatorname{Std}_{a\sim\pi_{t-1}(\cdot\mid x)}
            [\delta_{t-1}(x,a)]
            \vphantom{
                \frac{1}{\beta}
            }
        }_{\text{residual dispersion}}
        \times
        }
        \smash[b]{
        \underbrace{
            \sqrt{
                \chi^2
                \left(
                    \pi_t(\cdot\mid x)
                    \|
                    \pi_{t-1}(\cdot\mid x)
                \right)
            }
            \vphantom{
                \frac{1}{\beta}
            }
        }_{\text{policy update size}}
        }
    \Big\}.
\label{eq:value_shift_bound}
\end{equation}
That is, this magnitude is jointly controlled by the effective horizon, the dispersion of the action-wise residual, and the magnitude of the policy update.
\end{proposition}

\begin{proposition}[Gradient Bound of Value Lag]
\label{prop:gradient_bound}
Under the conditions of Lemmas \ref{prop:policy_drift} and \ref{lem:lag_representation} and the assumptions in Appendix~\ref{app:gradient_bound}, let $\lambda<\beta$ bound the expansion of the current-policy flow $\Phi_\tau$. Then
\begin{equation}
    \|\nabla\Delta_t\|_\infty
    \le \frac{1}{\beta-\lambda}\|\nabla g_t\|_\infty.
\end{equation}
That is, the gradient bound depends on closed-loop expansion through $1/(\beta-\lambda)$.
\end{proposition}

Proposition~\ref{prop:value_shift_bound} implies that value lag causes pronounced biases in \textbf{long-horizon tasks}, \textbf{large action-wise residual dispersion}, and when \textbf{policy shifts are rapid}, while Proposition~\ref{prop:gradient_bound} further shows that the lag gradient bound depends on how quickly trajectories starting from similar states move apart over time, as shown in Figure~\ref{fig:fail} (a).

\begin{wrapfigure}{r}{0.4\textwidth}
    \vspace{-12pt}
    \centering
    \includegraphics[width=\linewidth, trim=130 110 170 70, clip]{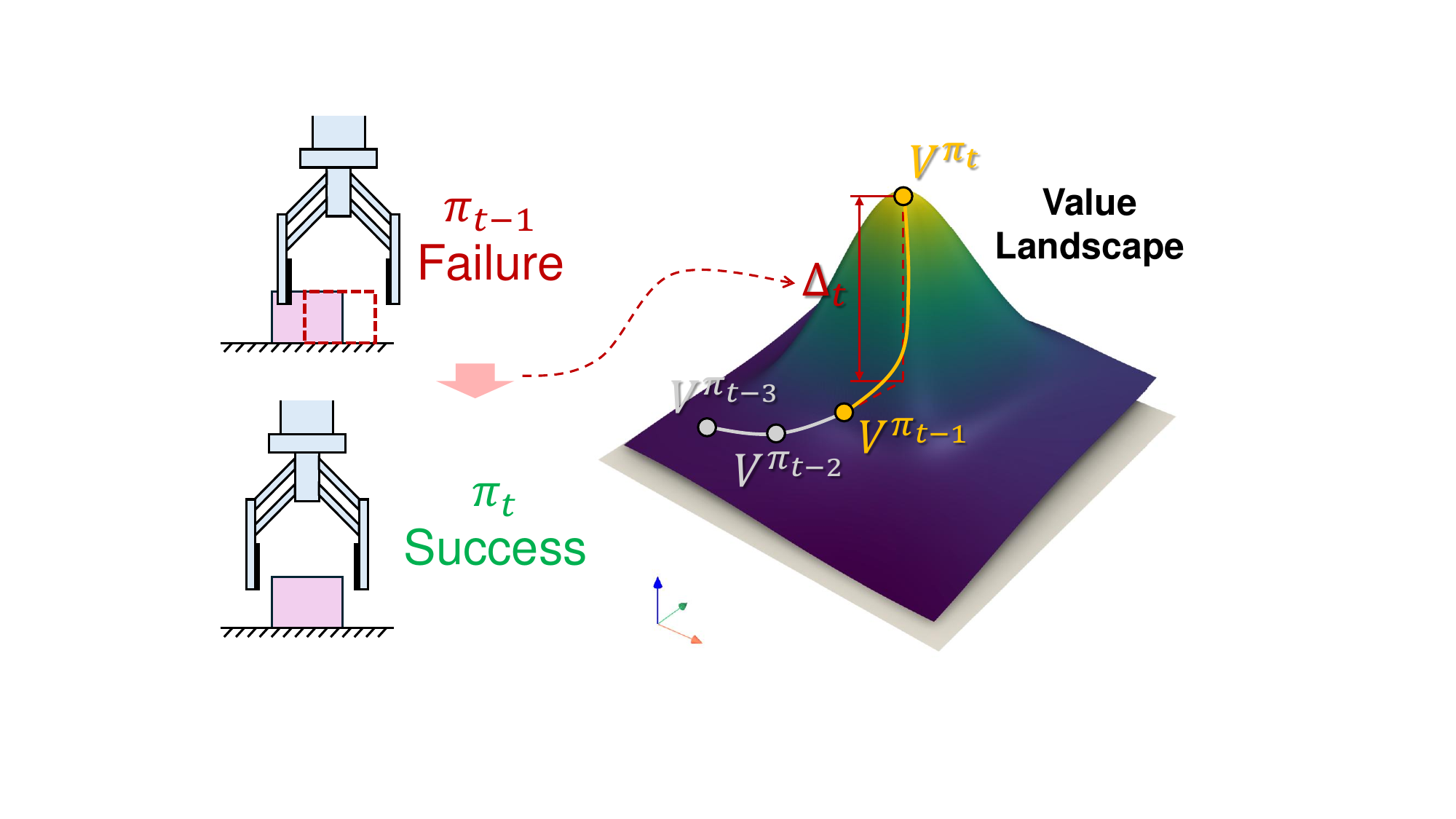}
    \vspace{-13pt}
    \caption{\textbf{Moderate policy change} can increase \textbf{substantial value deviation} in action-sensitive tasks.}
    \vspace{-15pt}
    \label{fig:fail2}
\end{wrapfigure}

These two bounds are particularly relevant in action-sensitive domains, such as embodied RL with long horizons and precise manipulation, where even nearby actions can lead to substantially different state transitions and long-term outcomes. In particular, $\operatorname{Std}_{a\sim\pi_{t-1}(\cdot\mid x)}[\delta_{t-1}(x,a)]$ in Equation~\ref{eq:value_shift_bound} captures how actions at the same state differentially affect the local policy-evaluation residual. This means even a moderate policy update can induce a large evaluation mismatch when it systematically shifts probability toward actions with different residuals, as shown in Figure~\ref{fig:fail2}. From Proposition~\ref{prop:gradient_bound}, these mismatches produce a larger policy-induced value shift in value space.

PPO uses advantages estimated under the old policy $\pi_{t-1}$ to optimize the current policy $\pi_t$, with IS adjusting their weights according to the probability ratio between the two policies. However, IS cannot correct the underlying value lag $\Delta_t$ between $V^{\pi_t}$ and $V^{\pi_{t-1}}$, as discussed in detail in Appendix~\ref{app:lag_implications}. Although PPO constrains policy updates to be small, this does not necessarily guarantee a correspondingly small value shift, particularly in action-sensitive tasks, as demonstrated by Propositions~\ref{prop:value_shift_bound} and~\ref{prop:gradient_bound}. When the value has a large error, IS merely assigns a larger weight to estimates from inaccurate values, which may introduce significant variance. Therefore, explicitly correcting the critic toward $V^{\pi_t}$ is necessary to mitigate policy-induced value lag.

\textbf{Numerical Example.} Consider a robotic arm grasping task, as shown in Figure~\ref{fig:fail2}. The robot must first approach the object correctly and then execute the correct grasp. A successful grasp yields a reward of $100$, and failure yields $0$. The probability of taking the correct action at each step, given that the preceding steps succeeded, increases from $0.40$ under the old policy $\pi_{t-1}$ to $0.48$ under the updated policy $\pi_t$. The importance ratio for each required action is therefore $0.48/0.40=1.2$, at the upper boundary of PPO’s clipping interval when the clipping parameter is $0.2$. Ignoring discounting, the expected return from the initial state increases from $0.40^2\times100=16$ to $0.48^2\times100=23.04$. Thus, an increase of just 8 percentage points in the action probability at each step produces a value shift of $7.04$, or $44\%$ of the old policy’s value. At this ratio, PPO scales the advantages computed using the old value function by $1.2$, which also scales any discrepancy between these advantages and those computed using the updated value function.

\section{Methodology}
\label{sec:method}

We introduce ISPO, which directly estimates the first-order policy-induced value shift using the existing rollout and constructs a corrected value target for the updated policy. Section~\ref{sec:anal} shows that the policy update first induces a local evaluation mismatch and that these local mismatches accumulate into the overall value shift. For PPO, however, the policy update is intentionally constrained to remain small. We assume that the expected discounted terminal value shift tends to zero as the horizon grows, as discussed in Appendix~\ref{app:lag_representation}. This leads to the following corollary:

\begin{corollary}[First-Order Value Change under Policy Updates]
\label{cor:first_order_value_shift}
Under the conditions of Lemmas~\ref{prop:policy_drift} and~\ref{lem:lag_representation}, let $\Delta\theta$ denote the policy-parameter increment, with $\pi_{t-1}=\pi_\theta$ and $\pi_t=\pi_{\theta+\Delta\theta}$. Suppose that the policy and its value function are twice continuously differentiable in $\theta$, and differentiation can be interchanged with the discounted expectation. Then
\begin{equation}
    \Delta_t(x)
    =
    (\Delta\theta)^\top\nabla_\theta V^{\pi_\theta}(x)
    +\mathcal O(\|\Delta\theta\|^2).
\label{eq:first_order_value_shift}
\end{equation}
The leading term is the directional derivative of the value function along the policy update.
\end{corollary}

This result suggests that, under the small policy updates of PPO, the local source term is already first-order in the policy change, while trajectory distribution corrections affect propagation only at second order. Therefore, the leading correction can be estimated from an existing $\pi_{t-1}$ rollout without fully importance-reweighting trajectories toward $\pi_t$, as in~\citet{pmlr-v80-espeholt18a}.

\subsection{First-Order Value-Shift Approximation}

Consider a rollout $\mathcal D_{t-1}=\{(x_i,a_i,R_i,x_i')\}_{i=1}^{N}$ under $\pi_{t-1}$, where $R_i$ is the accumulated reward over $\bar{s}$. We follow~\citet{mukherjee2023bridging} and approximate dynamics via forward differences, i.e., $f(x,a)\approx(x'-x)/\bar{s}$, avoiding explicit system solutions or world-model learning. Keep the critic $V_{\phi_{\mathrm{old}}}$ from before the current PPO iteration fixed as the reference value function. From Equation~\ref{eq:action_residual}, we construct a PINN-style policy-evaluation PDE residual from each observed transition as
\begin{equation}
    \widehat{\delta}_{t-1,s}
    =
    \frac{R_s}{\bar{s}}
    +
    \nabla_x V_{\phi_{\mathrm{old}}}(x_s)^\top
    \frac{x'_s-x_s}{\bar{s}}
    -
    \beta V_{\phi_{\mathrm{old}}}(x_s).
    \label{eq:method_residual}
\end{equation}
According to Lemma~\ref{prop:policy_drift}, we estimate its sample-wise contribution by
\begin{equation}
    \widehat g_s
    =
    \left[
    \operatorname{clip}
    \left(
    \rho_s,1-\epsilon_v,1+\epsilon_v
    \right)
    -1
    \right]
    \widehat{\delta}_{t-1,s},
    \label{eq:method_source}
\end{equation}
where $\epsilon_v>0$ controls the truncation of the importance ratio, and subtracting $1$ can remove dependence on any action-independent bias in $V_{\phi_{\mathrm{old}}}$, since $\mathbb{E}_{a\sim\pi_{t-1}}[\rho_s-1]=0$.

From Lemma~\ref{lem:lag_representation}, we estimate the value shift through a backward recursion over the existing rollout:
\begin{equation}
    \widehat{\Delta}_s
    =
    \bar{s}\,\widehat g_s
    +
    \gamma\widehat{\Delta}_{s+1},
    \qquad
    \widehat{\Delta}_M=0,
    \label{eq:method_shift}
\end{equation}
where $M$ denotes the terminal step index of a trajectory. For small policy updates, $\widehat{\Delta}_s$ approximates the first-order value change in Corollary~\ref{cor:first_order_value_shift} by accumulating local residual corrections along the existing rollout. This recursion resembles vanilla GAE, but each local correction uses only a single-step importance ratio rather than a cumulative trajectory ratio. Since the local correction is already first order in the policy change, replacing the behavior-state distribution with that of $\pi_t$ affects the estimate only at second order. Thus, Equation~\ref{eq:method_shift} can propagate these corrections along the $\pi_{t-1}$ trajectory while retaining the leading term and avoiding variance amplification from cumulative importance weights. A detailed analysis is provided in Appendix~\ref{app:is_variance}.

We then directly add the estimated value shift to the standard TD loss. Unlike prior PINN-style RL work~\citep{mukherjee2023bridging,pmlr-v235-lien24a,giammarino2026goal}, we do not optimize the PDE residual directly, avoiding inherent PINN training challenges such as gradient pathology. Instead, we treat this residual merely as a correction term to the TD loss. Let $\hat A_s^{\mathrm{old}}$ denote the GAE computed from $\mathcal D_{t-1}$ before the current policy update. The ISPO critic objective is
\begin{equation}
    \mathcal L_{\mathrm{ISPO}}(\phi)
    =
    \frac{1}{2}
    \mathbb E_{x_s\sim\mathcal D_{t-1}}
    \left[
    \left(
    V_\phi(x_s)
    -
    \operatorname{sg}
    \left[
    \hat A_s^{\mathrm{old}}
    +
    V_{\phi_{\mathrm{old}}}(x_s)
    +
    \hlblue{\alpha\widehat{\Delta}_s}
    \right]
    \right)^2
    \right],
    \label{eq:method_loss}
\end{equation}

where the correction scale $\alpha$ controls the magnitude of the correction. In this loss, $\hat A_s^{\mathrm{old}}+V_{\phi_{\mathrm{old}}}(x_s)$ retains the empirical value target of standard PPO, while $\widehat{\Delta}_s$ corrects this target toward the updated policy. In particular, the smaller the policy update, the smaller the correction. When the policy remains unchanged, $\rho_s=1$ and $\widehat{\Delta}_s=0$, so the correction vanishes.

\begin{wraptable}{R}{0.6\columnwidth}
\vspace{-30pt}
\small
\setlength{\intextsep}{0pt}
\setlength{\columnsep}{10pt}

\begin{minipage}{0.6\columnwidth}
\refstepcounter{algorithm}\label{alg:ispo}
\hrule
\vspace{3pt}
\textbf{Algorithm \thealgorithm: Importance-Sampled Policy-Shift Optimization}
\vspace{3pt}
\hrule
\vspace{3pt}

\begin{algorithmic}[1]
    \REQUIRE Behavior policy $\pi_{t-1}$, critic $V_\phi$, PPO epochs $K$, actor updates $m$, critic updates $n$, critic learning rate $\eta_\phi$
    \STATE Collect rollout $\mathcal D_{t-1}=\{(x_s,a_s,R_s,x'_s)\}$ using $\pi_{t-1}$
    \STATE Compute returns and GAE targets $\hat A_s^{\mathrm{old}}$ from $\mathcal D_{t-1}$

    \begingroup
    \color{ISPOOrange}
    \STATE Compute the local residuals $\widehat{\delta}_{t-1,s}$ using Equation~\ref{eq:method_residual}
    \endgroup
        
    \FOR{$\nu=1,\ldots,K$}
        \STATE Update actor by standard PPO loss $\mathcal L_{\mathrm{PPO}}(\theta)$ for $m$ times

        \begingroup
        \color{ISPOOrange}
        \STATE Recompute the current policy ratio $\rho_s$
        \STATE Compute $\widehat g_s$ using Equation~\ref{eq:method_source}
        \STATE Compute $\widehat{\Delta}_s$ by the backward recursion in Equation~\ref{eq:method_shift}
        \endgroup
            
        \FOR{$j=1,\ldots,n$}
            \begingroup
            \color{ISPOBlue}
            \STATE Construct the corrected critic objective $\mathcal L_{\mathrm{ISPO}}(\phi)$
            \STATE Update the critic by
            $
            \phi \leftarrow \phi-\eta_\phi\nabla_\phi \mathcal L_{\mathrm{ISPO}}(\phi)
            $
            \endgroup
        \ENDFOR

        \begingroup
        \color{ISPOOrange}
        \STATE Recompute GAE using the corrected critic $V_\phi$
        \endgroup
    \ENDFOR
\end{algorithmic}

\vspace{3pt}
\hrule
\end{minipage}
\vspace{-10pt}
\end{wraptable}

\subsection{Integration into PPO}
At each iteration, we collect a rollout under $\pi_{t-1}$ and compute the standard return and GAE targets, together with the local residuals in Equation~\ref{eq:method_residual} using the fixed critic $V_{\phi_{\mathrm{old}}}$. After each PPO actor update epoch, we recompute the policy ratios $\rho_s$, estimate the local source terms via Equation~\ref{eq:method_source}, and obtain the value shifts through Equation~\ref{eq:method_shift}. We then update the critic using Equation~\ref{eq:method_loss}, then recompute GAE for the next actor update. Algorithm~\ref{alg:ispo} summarizes the procedure, with orange steps for ISPO additions and blue steps for modifications to standard PPO.

\section{Experiments and Results}
Our experiments address the following research questions: \textit{RQ1.} Does value lag really exist? \textit{RQ2.} Does our ISPO truly mitigate it, and does ISPO consistently yield performance improvements? \textit{RQ3.} Do the performance gains align with theoretically predicted scenarios? \textit{RQ4.} Under which scenarios is our method not expected to yield performance improvements? \textit{RQ5.} Do the performance gains originate from IS, or from the GAE refresh itself? 

\subsection{Mechanism Verification}
\label{sec:mec1}

\begin{wrapfigure}{r}{0.6\textwidth}
    \vspace{-15pt}
    \centering
    \begin{tabular}{@{}c@{\hspace{5pt}}c@{}}
        \includegraphics[width=0.48\linewidth]{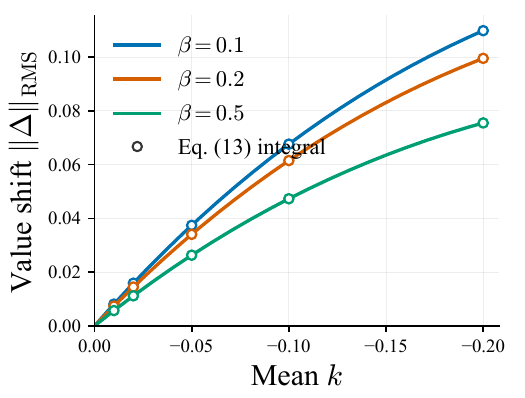} &
        \includegraphics[width=0.48\linewidth]{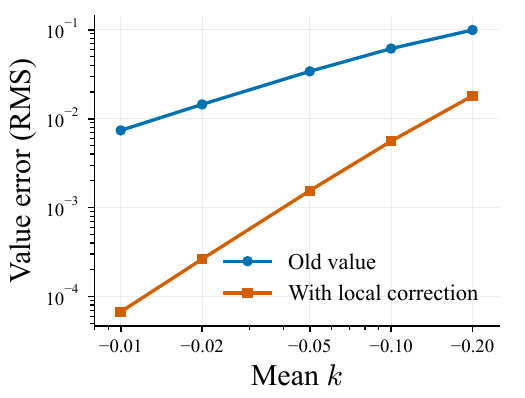} \\[0mm]

        \makebox[0.48\linewidth]{\footnotesize (a) \textbf{Policy-induced value lag}} & \makebox[0.48\linewidth]{\footnotesize (b) \textbf{First-order correction}}\\[-0.5ex]
    \end{tabular}
    \vspace{0pt}
    \caption{\textbf{Mechanism verification}. \textit{(a)} Analytical value lag and its reconstruction via Equation~\ref{eq:lag_representation}. \textit{(b)} Value estimation error before and after local correction.}
    \vspace{-10pt}
    \label{fig:mechanism}
\end{wrapfigure}

We first conduct a controlled toy Linear–Quadratic Regulator (LQR) experiment to examine how policy updates change the value function. We consider the scalar continuous-time system $f(x,a)=-x+a$ with $r(x,a)=-(x^2+a^2)$, and Gaussian policies $\pi_{k,v}(a\mid x)=\mathcal{N}(kx,v)$ with mean $kx$ and variance $v$. The analytical solution of the value is
\begin{equation}
    V^{k,v}(x) = -\frac{(1+k^2)x^2}{\beta+2-2k} - \frac{v}{\beta}.
    \label{eq:mec}
\end{equation}
We fix the variance at $v=0.25$ and vary the mean $k\in\{0,-0.01,-0.02,-0.05,-0.1,-0.2\}$ and discount rate $\beta\in\{0.1,0.2,0.5\}$, with the analytical value fixed at $k_{\mathrm{old}}=0$. This illustrates the discussion in Section~\ref{sec:anal}: the policy $\pi_{k,v}$ improves while the value function $V^{k,v}$ fails to track the change, causing value lag. Appendix~\ref{app:set_mec} provides more details and the derivation.

\textbf{RQ1: Mechanism Verification.} Figure~\ref{fig:mechanism} \textit{(a)} shows that policy updates induce a nonzero value lag even when the frozen critic represents the old policy, separating this effect from the critic approximation error. The lag increases with policy-update magnitude and is larger for smaller discount rates $\beta$. Numerically accumulating the local evaluation mismatch along new-policy trajectories closely matches the value shift, supporting Equation~\ref{eq:lag_representation}. Figure~\ref{fig:mechanism} \textit{(b)} shows that accumulating the local correction along old-policy trajectories substantially reduces value estimation error, with greater improvement for smaller updates, consistent with the first-order approximation underlying ISPO.

\subsection{Main Experiment}

We consider MuJoCo environments~\citep{todorov2012mujoco} and train using the Gymnasium framework~\citep{towers2024gymnasium}. We select six benchmark tasks: \texttt{HalfCheetah}, \texttt{Swimmer}, \texttt{Hopper}, \texttt{Walker2D}, \texttt{Ant}, and \texttt{Reacher}. We compare our method against six baselines: standard PPO~\citep{schulman2017proximal}, PPO + V-trace~\citep{pmlr-v80-espeholt18a} (PPO with off-policy correction), PeVFA-PPO~\citep{tang2022pevfa} (policy-conditioned value generalization), HJBPPO~\citep{mukherjee2023bridging} (HJB/PINN-based critic regularization), VPG-repeat-50~\citep{wang2025improving} (enhanced value estimation through additional critic updates), and RV-PPO~\citep{hoftmann2026relative} (relative value-difference learning). We run experiments on a workstation with an Intel Core Ultra-9 285K processor and an NVIDIA GeForce RTX-5090 GPU. For each environment, we average evaluations over $5$ random seeds. More details are in Appendix~\ref{app:set_main}.

\begin{figure}[t]
	\centering
        \begin{tabular}{@{}c@{}c@{}c@{}}
            \multicolumn{3}{@{}c@{}}{\includegraphics[width=0.9\linewidth, trim=0 15 0 15, clip]{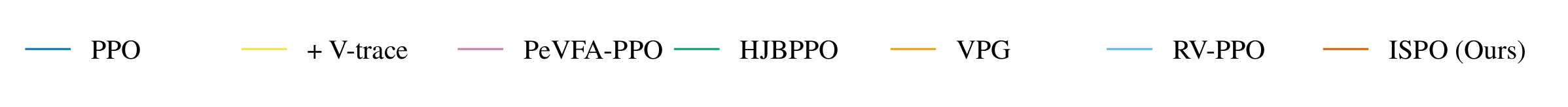}} \\[-1mm]

            \includegraphics[width=0.32\linewidth]{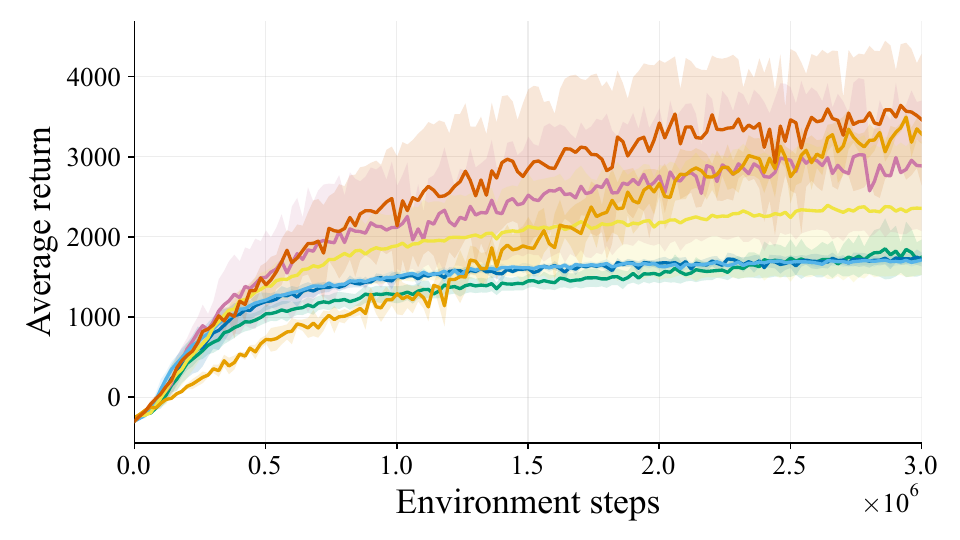} &
            \includegraphics[width=0.32\linewidth]{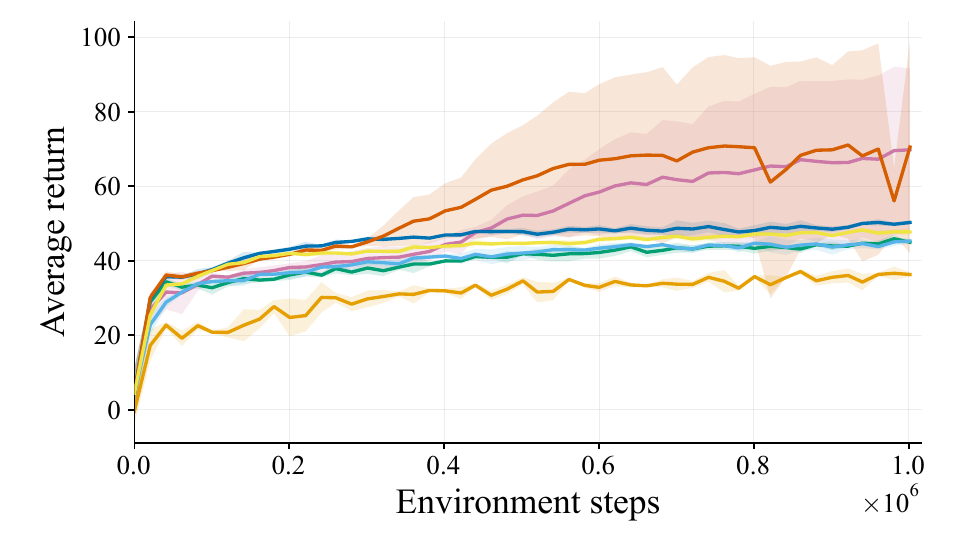} &
            \includegraphics[width=0.32\linewidth]{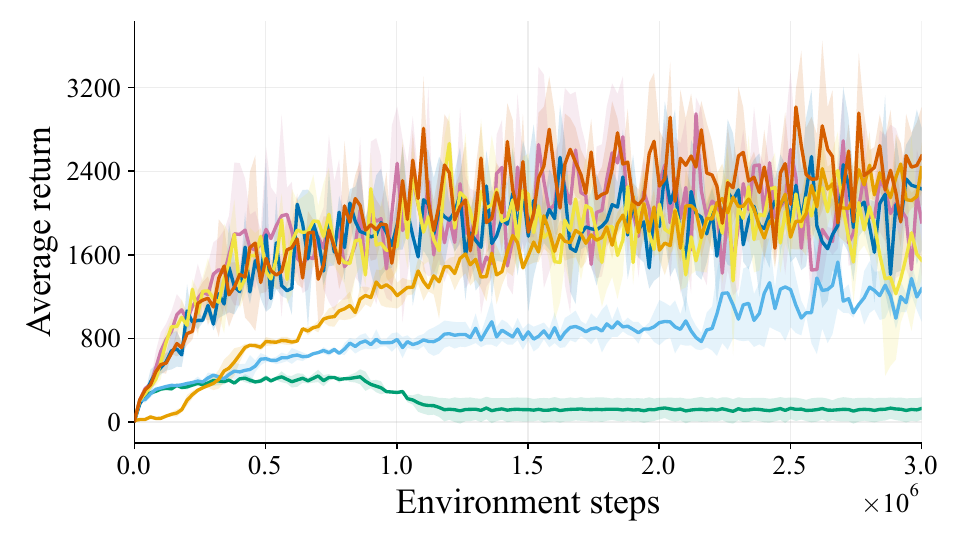} \\[0mm]
            \makebox[0.32\linewidth]{\footnotesize (a) HalfCheetah} & \makebox[0.32\linewidth]{\footnotesize (b) Swimmer} & \makebox[0.32\linewidth]{\footnotesize (c) Hopper}\\[0mm]
                        
            \includegraphics[width=0.32\linewidth]{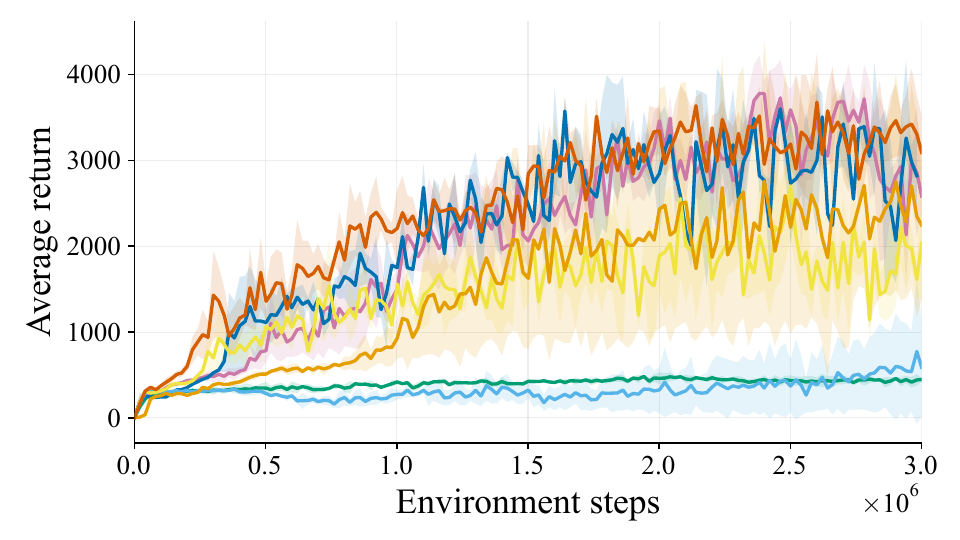} &
            \includegraphics[width=0.32\linewidth]{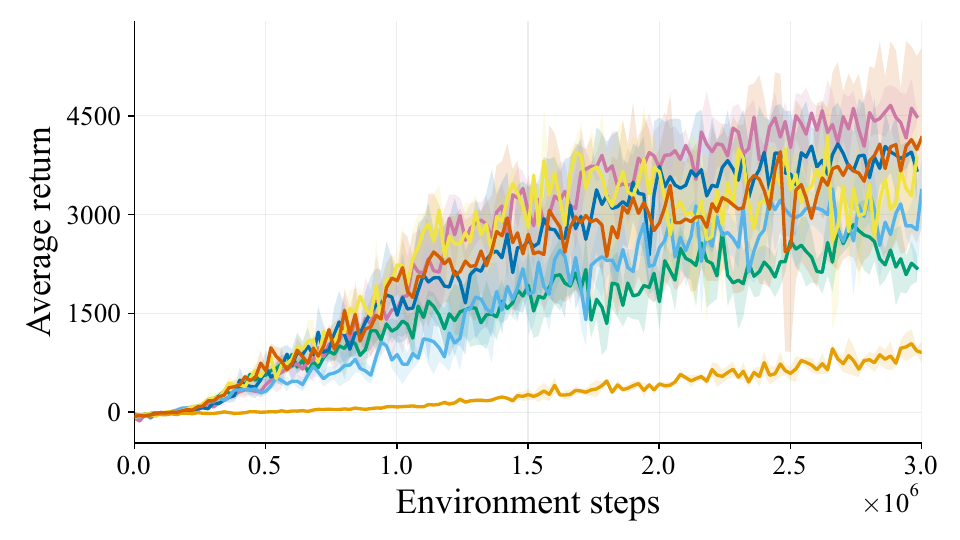} &
            \includegraphics[width=0.32\linewidth]{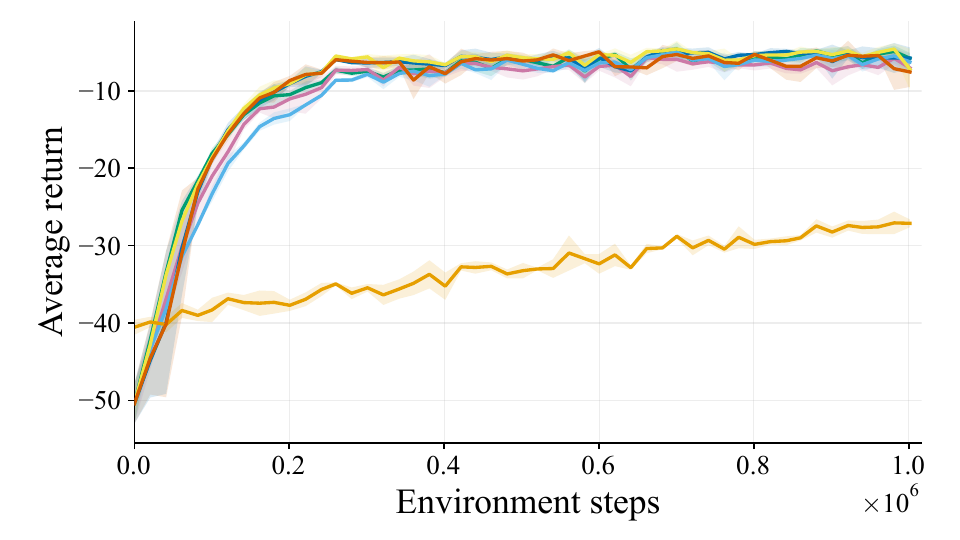} \\[0mm]

            \makebox[0.32\linewidth]{\footnotesize (d) Walker2D} & \makebox[0.32\linewidth]{\footnotesize (e) Ant} & \makebox[0.32\linewidth]{\footnotesize (f) Reacher}\\[-0.5ex]
        \end{tabular}
	\caption{\textbf{Average return curve during the training process.} Solid curves show mean return across $5$ random seeds, and shaded regions indicate $\pm 1$ standard deviation.}
	\label{fig:rst}
\end{figure}

\textbf{RQ2: Performance Comparison.} Figure~\ref{fig:rst} and Table~\ref{tab:results} show that ISPO improves PPO across several MuJoCo tasks, with particularly clear gains on \texttt{HalfCheetah} and \texttt{Swimmer}. On \texttt{HalfCheetah}, its advantage persists throughout the latter half of training; on \texttt{Swimmer}, ISPO continues to improve after PPO has largely plateaued. ISPO also achieves competitive returns on \texttt{Hopper}, \texttt{Walker2D} and \texttt{Ant} without introducing new learnable parameters. This advantage suggests that it improves synchronization between policy updates and value feedback, allowing gains in sustained locomotion and sequential coordination to be reflected more promptly in advantage estimates. For example, in the long-horizon \texttt{Swimmer} task, the agent must continuously coordinate body movements to generate propulsion through fluid interaction, while small policy changes can substantially affect propulsive forces over the horizon. Similarly, in \texttt{HalfCheetah}, small changes in joint torques can cause the agent to fall and sharply reduce cumulative returns. These examples illustrate the sensitivity of the value to policy changes discussed in Figure~\ref{fig:fail2}.

\begin{table}[t]
\caption{\textbf{Performance on final step} (mean $\pm 1$ std.). \textbf{Bold} indicates the highest mean return in each task, while the improvement is calculated based on the comparison with vanilla PPO.}
\label{tab:results}
\centering

\resizebox{\textwidth}{!}{
\begin{tabular}{l|cccccc|cc}
\toprule
 & PPO & + V-trace & PeVFA-PPO & HJBPPO & VPG & RV-PPO & ISPO & Improvement\\
 & (\citeyear{schulman2017proximal}) & (\citeyear{pmlr-v80-espeholt18a}) & (\citeyear{tang2022pevfa}) & (\citeyear{mukherjee2023bridging}) & (\citeyear{wang2025improving}) & (\citeyear{hoftmann2026relative}) & (Ours) & \\
\midrule
    HalfCheetah & $1719 \pm 87$             & $2356 \pm 831$            & $2886 \pm 814$ & $1746 \pm 221$    & $3285 \pm 123$    & $1711 \pm 42$ & $\mathbf{3463 \pm 821}$ & $+101.45\%$\\
    
    Swimmer     & $50.3 \pm 0.6$            & $47.7 \pm 1.0$            & $69.8 \pm 21.9$& $45.0 \pm 0.1$    & $36.3 \pm 0.6$    & $45.3 \pm 0.7$& $\mathbf{70.5 \pm 28.5}$& $+40.16\%$\\
    
    Hopper      & $2230 \pm 584$            & $1549 \pm 172$            & $1915 \pm 516$ & $130 \pm 106$      & $2433 \pm 241$    & $1273 \pm 313$ & $\mathbf{2545 \pm 469}$  & $+14.13\%$\\
    
    Walker2D    & $2820 \pm 532$             & $2035 \pm 645$            & $2585 \pm 199$         & $447 \pm 23$      & $2246 \pm 872$    & $588 \pm 570$   & $\mathbf{3093 \pm 434}$ & $+9.68\%$\\
    
    Ant         & $3676 \pm 451$             & $3863 \pm 742$             & $\mathbf{4492 \pm 106}$ & $2188 \pm 207$    & $907 \pm 160$      & $3366 \pm 440$ & $4168 \pm 1364$          & $+13.38\%$ \\
    
    Reacher     & $\mathbf{-5.7 \pm 1.4}$   & $-7.2 \pm 2.6$            & $-7.0 \pm 0.8$ & $-5.8 \pm 0.7$    & $-27.1 \pm 0.5$   & $-6.2 \pm 1.1$& $-7.5 \pm 1.9$ & - \\
\bottomrule
\end{tabular}
}
\end{table}

\begin{wrapfigure}{r}{0.35\textwidth}
    \vspace{-0pt}
    \centering
    \includegraphics[width=\linewidth]{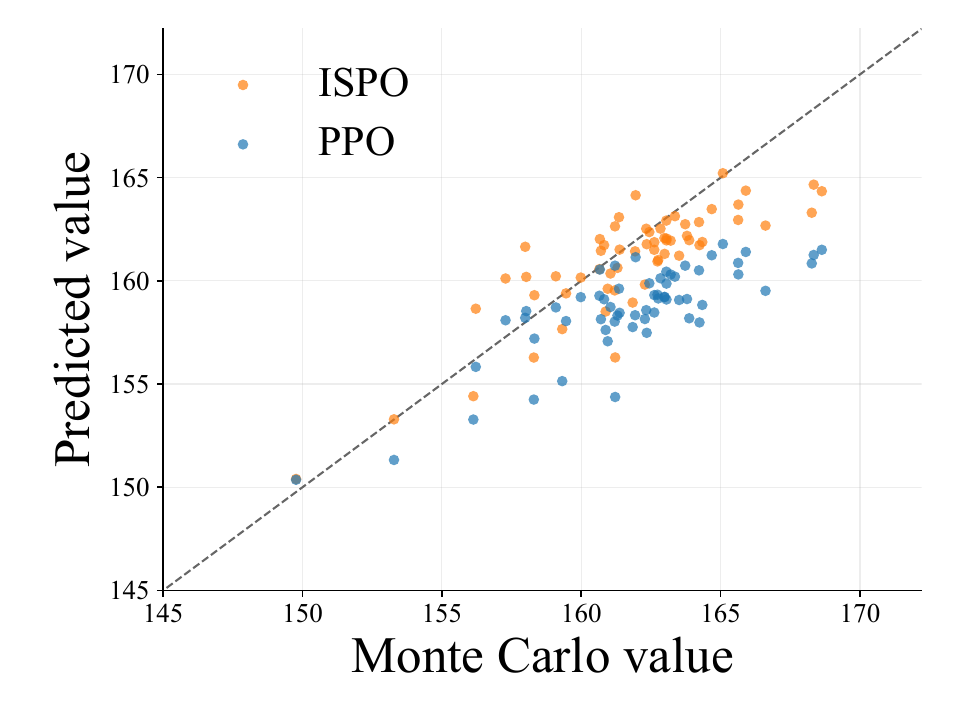}
    \vspace{-20pt}
    \caption{\textbf{Critic calibration} on \texttt{HalfCheetah} final checkpoint.}
    \vspace{-15pt}
    \label{fig:calibration}
\end{wrapfigure}

Following~\citet{tang2022pevfa}, we present critic value calibration on the final checkpoint of \texttt{HalfCheetah} in Figure~\ref{fig:calibration}. Each point represents the relationship between the critic's predicted value and the ground-truth Monte Carlo rollout for a given initial state. Consequently, points closer to the diagonal indicate that the critic estimates the true value more accurately. As observed, standard PPO exhibits relatively pronounced underestimation of the value function, consistent with our analysis in Section~\ref{sec:lagq}. In contrast, ISPO partially mitigates this underestimation, leading to more accurate value estimates. This result directly confirms the effectiveness of our correction method.

To evaluate the stability of our method under complex policies, we conduct our experiments in an embodied manipulation scenario using RLinf~\citep{318471}, a scalable and flexible RL infrastructure for robotics. We evaluate GR00T N1.5~\citep{bjorck2025gr00t} on the LIBERO benchmark~\citep{NEURIPS2023_8c3c6668} (including the \texttt{Spatial}, \texttt{Object}, \texttt{Goal}, and \texttt{Long} task suites). Because training is confined to the flow-matching action expert, we adopt the noise-injection approach from Flow-SDE~\citep{NEURIPS2025_3a10c465}. More details are in Appendix~\ref{app:set_main_}.

\begin{wrapfigure}{r}{0.55\textwidth}
    \vspace{-13pt}
    \centering
    \begin{tabular}{@{}c@{}c@{}c@{}c@{}}
        \makebox[0.25\linewidth]{\footnotesize Spatial} &
        \makebox[0.25\linewidth]{\footnotesize Object} &
        \makebox[0.25\linewidth]{\footnotesize Goal} &
        \makebox[0.25\linewidth]{\footnotesize Long} \\[0mm]
        
        \includegraphics[width=0.25\linewidth]{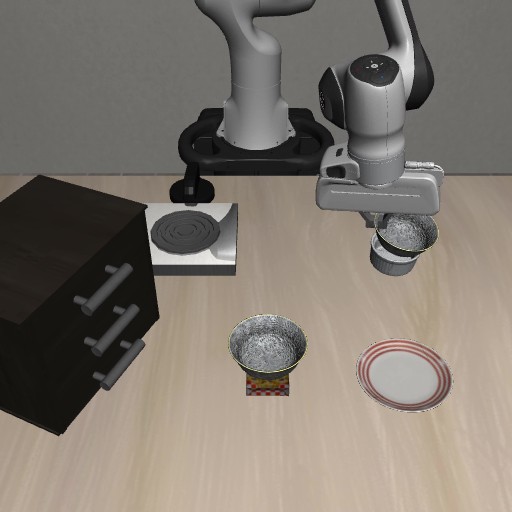} &
        \includegraphics[width=0.25\linewidth]{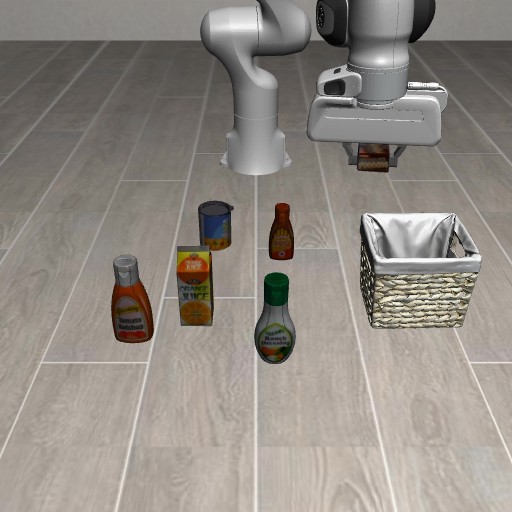} &
        \includegraphics[width=0.25\linewidth]{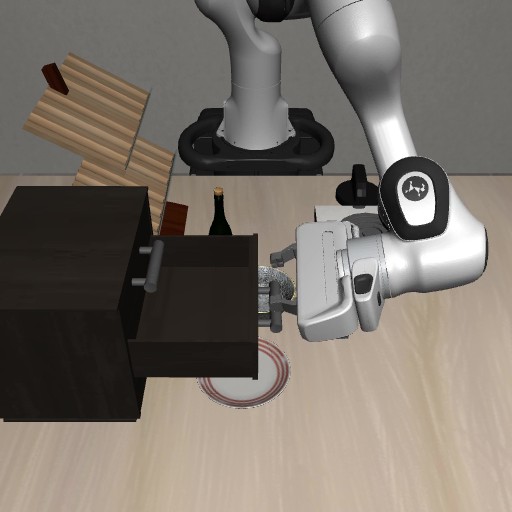} & 
        \includegraphics[width=0.25\linewidth]{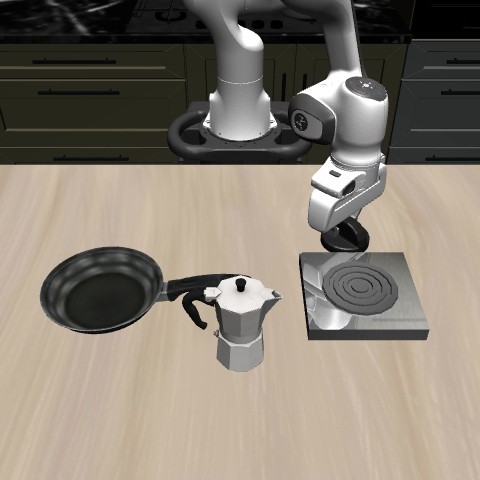} \\[0mm]
    \end{tabular}
    \vspace{-5pt}
    \captionof{figure}{\textbf{Illustration of embodied tasks.}}
    \label{fig:emb}
     \vspace{-10pt}
\end{wrapfigure}

{
\parfillskip=0pt
\textbf{RQ3: Complex Embodied Tasks.} Table~\ref{tab:sr} presents the final success rate across the LIBERO suites, demonstrating that our ISPO outperforms standard PPO across the majority of configurations. As RL methods already reach performance saturation on LIBERO, we use this benchmark mainly for in-distribution validation, con-
\par
}

\begin{wraptable}{r}{0.55\linewidth}
    \vspace{3pt}
    \captionof{table}{\textbf{Success rate ($\%$) on embodied tasks}.}
    \resizebox{\linewidth}{!}{
    \begin{tabular}{l|ccc|cc}
        \toprule
        & Few-Shot SFT & Flow-SDE-PPO & Flow-SDE-GRPO & ISPO (Ours) \\
        \midrule
        Spatial & $41.4\%$ & $96.6\%$  & $93.0\%$ & $\mathbf{98.8\%}$ \\
        Object  & $58.6\%$ & $\mathbf{100.0\%}$ & $98.6\%$ & $99.4\%$ \\
        Goal    & $48.2\%$ & $93.8\%$  & $86.4\%$ & $\mathbf{95.5\%}$ \\
        Long    & $61.9\%$ & $95.6\%$  & $91.7\%$ & $\mathbf{97.2\%}$ \\
        \bottomrule
    \end{tabular}
    }
    \label{tab:sr}
    \vspace{-10pt}
\end{wraptable}

firming that our method achieves further improvements on long-horizon tasks relative to standard baselines without significant trade-offs.

\textbf{RQ4: Limitation Analysis.} On the \texttt{Reacher} in Figure~\ref{fig:rst}, ISPO and most baselines show similar learning curves and final returns. Since its reward depends directly on the Euclidean distance between the fingertip and the target, the value function is less policy-sensitive, leaving little room for correction when policy-induced value lag is small (Proposition~\ref{prop:value_shift_bound}). In this regime, PPO's own IS may already sufficiently correct the policy mismatch, while ISPO does not anticipate further improvement, which is consistent with our discussion in Section~\ref{sec:anal}.

In addition, we discuss several additional questions in Appendix~\ref{app:addex}, including the computational overhead of ISPO (Appendix~\ref{app:runtime}), the comparison between the PDE and TD residuals (Appendix~\ref{app:td_residual}), and the frequency of importance-ratio clipping during training (Appendix~\ref{app:clipping_frequency}).

\subsection{Ablation Study}
\label{sec:abl}

We conduct a parameter sweep over $\alpha \in \{0, 0.25, 0.5, 0.75, 1, 2.5, 5, 10\}$ on the \texttt{HalfCheetah}, \texttt{Hopper} and \texttt{Ant} benchmarks, where $\alpha = 0$ corresponds to completely disabling the shift in Equation~\ref{eq:method_loss} to isolate the contribution of the GAE refresh. All other hyperparameters remain consistent with the main experiment, and we keep the environmental steps at $1\times 10^6$.

\begin{wraptable}{r}{0.53\linewidth}
    \vspace{-8pt}
    \centering
    \caption{\textbf{Results of ablation study.}}
    \resizebox{\linewidth}{!}{
    \begin{tabular}{l@{}l|ccc}
        \toprule
        \multicolumn{2}{l|}{\textbf{Configuration}} & \multicolumn{3}{c}{\textbf{Return} (Mean $\pm 1$ Std.)} \\
        & & HalfCheetah & Hopper & Ant\\
        
        \midrule
        PPO
        &                   & $1516 \pm 53$ & $1889 \pm 241$ & $1473 \pm 421$\\
        ISPO with
        & $\ \alpha=0$      & $1776 \pm 263$ & $1844 \pm 271$ & $1694 \pm 288$\\
        & $\ \alpha=0.25$   & $2167 \pm 460$ & $2021 \pm 177$ & $\mathbf{1987 \pm 792}$\\
        & $\ \alpha=0.5$    & $2121 \pm 523$ & $2147 \pm 488$ & $1576 \pm 339$\\
        & $\ \alpha=0.75$   & $\mathbf{2500 \pm 814}$ & $\mathbf{2499 \pm 497}$ & $1770 \pm 152$\\
        & $\ \alpha=1$      & $1814 \pm 323$ & $2139 \pm 94$ & $1334 \pm 249$\\
        & $\ \alpha=2.5$    & $1676 \pm 370$ & $1639 \pm 227$ & $630 \pm 29$\\
        & $\ \alpha=5$      & $1263 \pm 37$  & $1529 \pm 133$ & $835 \pm 90$\\
        & $\ \alpha=10$     & $994 \pm 174$  & $1345 \pm 256$ & $715 \pm 107$\\
        \bottomrule
    \end{tabular}
    }
    \label{tab:ablation}
    \vspace{-10pt}
\end{wraptable}

\textbf{RQ5: Ablation Study.} Table~\ref{tab:ablation} examines the correction scale $\alpha$ on \texttt{HalfCheetah}, \texttt{Hopper} and \texttt{Ant}. Overall, in most settings, the correction term in Equation~\ref{eq:method_loss} yields gains over refreshing GAE alone when $\alpha \le 1$. On \texttt{HalfCheetah} and \texttt{Hopper} benchmarks, the largest gains are achieved at $\alpha = 0.75$. On the \texttt{Ant} benchmark, introducing a modest correction with $\alpha=0.25$ raises the mean return to $1987$, the highest among the tested configurations. This result suggests that relying solely on GAE refreshes is insufficient to consistently boost performance, whereas appropriate correction can better approximate $V^{\pi_t}$. However, increasing $\alpha$ too much generally degrades performance because it may introduce excessive estimated noise for the value loss, consistent with the local nature of our correction.

\section{Conclusion}

In this work, we characterize policy-induced value lag in on-policy RL through a policy evaluation PDE and propose ISPO to correct the critic toward the updated policy using local IS. Experiments show that ISPO improves performance without additional environment interaction or learnable parameters. Future work includes analyzing value lag in viscosity-solution settings such as contact-rich manipulation and investigating how to improve ISPO for such scenarios. Deriving convergence guarantees for ISPO within the mirror learning framework of~\citet{pmlr-v162-grudzien22a} is also an interesting direction for future work.

%\newpage

\subsection*{AI use statement}

% (This section is \textbf{required} and does not count toward the page limit.)

% In this work, we used generative AI tools for [tasks with required disclosure].
% We have not used generative AI tools for [other tasks with required disclosure],
% and [the rest of the required disclosure tasks] are not applicable to this work.
% Additionally, we used generative AI tools for [tasks with recommended
% disclosure]. We have reviewed all AI-assisted work. [Elaborate. For example, “we
% checked LLM-generated research ideas for potential plagiarism through a manual
% literature survey”, “LLM-generated code was verified and tested for correctness
% by 2 authors”, etc.]. We take responsibility for the final content of this work,
% including text, claims or artifacts produced with the aid of generative AI.

In this work, we used generative AI tools for no tasks with required disclosure. We did not use generative AI tools to develop theoretical models or conceptual frameworks, formulate or prove mathematical claims, propose or refine hypotheses, design research methodology or experiments, implement methods, or interpret results, and the remaining required disclosure tasks are not applicable to this work. Additionally, we used generative AI tools for editing author-written text to improve grammar, clarity, and readability. We have reviewed all AI-assisted work. The authors manually checked all AI-assisted edits to ensure they did not alter the technical content or scientific meaning. We take responsibility for the final content of this work, including text, claims, or artifacts produced with the aid of generative AI.

% See the ICLR 2027 AI Policy for Authors for more details. This statement should
% not be more than 1 page.

\subsection*{Reproducibility statement}

We take several steps to facilitate reproducibility. We provide all assumptions and complete proofs of the theoretical results in Appendix~\ref{sec:theoretical_proofs}. We also report detailed experimental settings in Appendix~\ref{app:set}, including the analytical LQR setup, environment configurations, network architectures, training hyperparameters, baseline-specific settings, evaluation protocols, and random-seed specifications. For the embodied manipulation experiments, we report the benchmark, model, training configuration, and evaluation protocol used. We evaluate all reported results over multiple independent random seeds whenever applicable. In addition, the \href{https://github.com/YichenLuo-0/ISPO}{open-source repository} provides the ISPO implementation, baseline configurations, and scripts needed to reproduce the main experiments, ablations, tables, and figures in this paper.

% (This section is \textbf{recommended} and does not count toward the page limit.)

% It is important that the work published in ICLR is reproducible. Authors are
% strongly encouraged to include a paragraph-long Reproducibility Statement at the
% end of the main text (before references) to discuss the efforts that have been
% made to ensure reproducibility. This paragraph should not itself describe
% details needed for reproducing the results, but rather reference the parts of
% the main paper, appendix, and supplemental materials that will help with
% reproducibility. For example, for novel models or algorithms, a link to an
% anonymous downloadable source code can be submitted as supplementary materials;
% for theoretical results, clear explanations of any assumptions and a complete
% proof of the claims can be included in the appendix; for any datasets used in
% the experiments, a complete description of the data processing steps can be
% provided in the supplementary materials. Each of the above are examples of
% things that can be referenced in the reproducibility statement.

\subsubsection*{Author Contributions}
\textbf{Yichen Luo} conceptualized this research, proposed the ISPO methodology, conducted the primary theoretical analysis, developed the experimental codebase, wrote the original manuscript, and performed a part of the numerical experiments. \textbf{Dongxiao Hu} participated in most discussions on this paper and completed most of the experiments, including theoretical analysis of the robot, experimental setup, and experimental execution. \textbf{Sichao Liu} refined the manuscript's presentation, participated in regular project meetings, and provided guidance during the rebuttal period. \textbf{Ming Xiao} provided research funding and fulfilled the primary supervisory responsibilities. \textbf{Zhibo Pang} provided partial computational resources and participated in early-stage discussions on the initial ideas for this paper.

\subsubsection*{Acknowledgments}
Yichen Luo is supported by the China Scholarship Council for his PhD study at KTH Royal Institute of Technology, Sweden (No. 202408320060). This work was supported in part by the Swedish Innovation Agency (VINNOVA) under Project 2024-02435, “Integrating Large Artificial Intelligence Models into 6G Mobile Networks,” and under Project 2026-03887, “NetZeRo – Net-Zero Robotics: Adaptive robots enabling resource-efficient, circular and resilient manufacturing,” in part by the Swedish Strategic Foundation (SSF) under Project STP25-0019, “AI-Native Edge Intelligence for Future Wireless Networks,” and Project IPD26-0008, “Physical AI-enabled policy learning for robot manipulation.”  This work was also supported in part by the National Science and Technology Major Project of China (Grant No. 2026ZD1612302), in part by the Beijing Natural Science Foundation International Scientists Project (Grant No. IS26042), in part by the State Key Laboratory of High-end Heavy-load Robots (Open Fund Project No. HHR2026010110), and in part by the Swedish Research Council under Project 2026-06568.

The authors thank \textbf{Donghao Song} for pointing out shortcomings in the experiments, engaging in in-depth discussions, and contributing to the experimental design; \textbf{Yaoxu Wang} for adapting the \textit{RLinf} project, primarily focusing on parallel scheduling across different computing clusters (\textit{NVIDIA Series, HUAWEI Ascend, and Moore Threads}), and conducting multiple experimental evaluations; and \textbf{Su Zhang} for contributing to the mathematical derivations and theoretical analysis.

\bibliography{iclr2027_conference}
\bibliographystyle{iclr2027_conference}

\newpage
\appendix

\addtocontents{toc}{\protect\setcounter{tocdepth}{1}}
\tableofcontents

\section{Notation}

\begin{table}[ht]
    \centering
    \caption{Summary of the main notation used throughout this paper.}
    \label{tab:notation}
    \small
    \setlength{\tabcolsep}{4pt}
    \renewcommand{\arraystretch}{1.12}
    \begin{tabularx}{\textwidth}{@{}lX | lX@{}}
        \toprule
        \textbf{Symbol} & \textbf{Description}
        & \textbf{Symbol} & \textbf{Description} \\
        \midrule
        
        $x\in\mathcal X$
        & State and state space.
        &
        $a\in\mathcal A$
        & Action and action space.
        \\
        
        $s$
        & Discrete MDP step index.
        &
        $t$
        & Policy-update iteration index.
        \\
        
        $\tau$
        & Continuous-time variable.
        &
        $\bar{s}$
        & Time interval between two consecutive MDP steps.
        \\
        
        $\gamma$
        & Discrete-time discount factor.
        &
        $\beta$
        & Continuous-time discount rate, with
        $\gamma=e^{-\beta\bar{s}}$.
        \\

        $r(x,a)$
        & Instantaneous reward rate.
        &
        $f(x,a)$
        & Continuous-time system dynamics.
        \\

        \midrule
        $\Phi_\tau(x)$
        & State flow under the current policy $\pi_t$.
        &
        $\lambda$
        & Uniform growth bound of the current-policy flow.
        \\
        
        $R_s$
        & Accumulated reward over one interval $\bar{s}$.
        &
        $\mathcal D_{t-1}$
        & Rollout collected under the behavior policy $\pi_{t-1}$.
        \\
        
        $\pi_\theta$
        & Stochastic policy parameterized by $\theta$.
        &
        $\pi_t,\pi_{t-1}$
        & Current and behavior policies at iteration $t$.
        \\
        
        $\Delta\theta$
        & Policy-parameter increment from $\pi_{t-1}$ to $\pi_t$.
        &
        $\chi^2(\pi_t\|\pi_{t-1})$
        & Chi-squared divergence measuring policy shift.
        \\

        \midrule
        $V^\pi$
        & Exact value function under policy $\pi$.
        &
        $V^\star$
        & Optimal value function.
        \\
        
        $V_\phi$
        & Critic parameterized by $\phi$.
        &
        $V_{\phi_{\mathrm{old}}}$
        & Frozen reference critic before the current PPO iteration.
        \\
        
        $\nabla_x V$
        & Gradient of the value function with respect to the state.
        &
        $\Delta_t(x)$
        & Policy-induced value shift
        $V^{\pi_t}(x)-V^{\pi_{t-1}}(x)$.
        \\
        
        $\delta_{t-1}(x,a)$
        & Action-wise policy-evaluation residual of
        $V^{\pi_{t-1}}$.
        &
        $g_t(x)$
        & Local source term induced by the policy update.
        \\
        
        $\widehat{\delta}_{t-1,s}$
        & Sample-based policy-evaluation PDE residual.
        &
        $\widehat g_s$
        & Sample estimate of the local source contribution.
        \\

        \midrule
        $\widehat{\Delta}_s$
        & Estimated first-order value shift at step $s$.
        &
        $\alpha$
        & Scale of the ISPO value-shift correction.
        \\
        
        $\epsilon_v$
        & ISPO importance-ratio clipping threshold.
        &
        $\operatorname{sg}[\cdot]$
        & Stop-gradient operator.
        \\
        
        $\rho_s$
        & Single-step importance ratio used by PPO/ISPO.
        &
        $\epsilon$
        & PPO policy-ratio clipping threshold.
        \\
        
        $\hat A_s$
        & Estimated advantage at step $s$.
        &
        $\hat A_s^{\mathrm{old}}$
        & GAE computed before the current policy update.
        \\

        \midrule
        $\mathcal L_{\mathrm{PPO}}$
        & PPO clipped actor objective.
        &
        $\mathcal L_{\mathrm{ISPO}}$
        & ISPO-corrected critic objective.
        \\
        
        $K$
        & Number of PPO epochs per rollout.
        &
        $m,n$
        & Number of actor and critic updates, respectively.
        \\
        
        $\eta_\phi$
        & Critic learning rate.
        &
        $M$
        & Terminal step index of a rollout.
        \\
        
        \bottomrule
    \end{tabularx}
\end{table}

\section{Theoretical Proofs}
\label{sec:theoretical_proofs}

\subsection{Proof of Lemma~\ref{prop:policy_drift}}
\label{app:policy_drift}

\begin{assumption}[Absolute Continuity]
\label{ass:policy_absolute_continuity}
For the state $x$ under consideration, the current policy is absolutely continuous with respect to the behavior policy:
\begin{equation}
    \pi_t(\cdot\mid x)\ll\pi_{t-1}(\cdot\mid x).
\end{equation}
\end{assumption}

\begin{assumption}[Finite Second Moments]
\label{ass:residual_ratio_second_moments}
For the state $x$ under consideration, the policy-evaluation residual $\delta$ and importance ratio $\rho$ have finite second moments under the behavior policy:
\begin{equation}
    \mathbb E_{a\sim\pi_{t-1}(\cdot\mid x)}
    [\delta_{t-1}(x,a)^2]<\infty,
    \qquad
    \mathbb E_{a\sim\pi_{t-1}(\cdot\mid x)}
    [\rho_t(x,a)^2]<\infty.
\end{equation}
\end{assumption}

\begin{lemma}[Policy Update Induces Local Evaluation Mismatch]
See Lemma~\ref{prop:policy_drift}.
\end{lemma}

\begin{proof}
Since the value $V^{\pi_{t-1}}$ satisfies Equation~\ref{eq:policy_evaluation}, the residual defined in Equation~\ref{eq:action_residual} has a zero expectation under $\pi_{t-1}$:
\begin{equation}
    \begin{aligned}
        \mathbb E_{a\sim\pi_{t-1}(\cdot\mid x)}
        \left[
        \delta_{t-1}(x,a)
        \right]
        &=
        \mathbb E_{a\sim\pi_{t-1}(\cdot\mid x)}
        \left[
        r(x,a)
        +
        \nabla V^{\pi_{t-1}}(x)^\top f(x,a)
        \right]
        -
        \beta V^{\pi_{t-1}}(x)\\
        &=
        0.
    \end{aligned}
    \label{eq:app_residual_mean}
\end{equation}
Meanwhile, absolute continuity and the definition of $\rho_t$ give
\begin{equation}
\begin{aligned}
    \mathbb E_{a\sim\pi_{t-1}(\cdot\mid x)}
    \left[
    \rho_t(x,a)
    \right]
    &=
    \int_{\mathcal A}
    \rho_t(x,a)\,\pi_{t-1}(da\mid x)\\
    &=
    1.
    \end{aligned}
    \label{eq:app_ratio_mean}
\end{equation}
Using IS, the source term in Equation~\ref{eq:source} can therefore be rewritten as
\begin{equation}
    \begin{aligned}
        g_t(x)
        &=
        \mathbb E_{a\sim\pi_t(\cdot\mid x)}
        \left[
        \delta_{t-1}(x,a)
        \right]\\
        &=
        \mathbb E_{a\sim\pi_{t-1}(\cdot\mid x)}
        \left[
        \rho_t(x,a)\delta_{t-1}(x,a)
        \right]\\
                &=
        \mathbb E_{a\sim\pi_{t-1}(\cdot\mid x)}
        \left[
        \left(\rho_t(x,a)-1\right)
        \delta_{t-1}(x,a)
        \right]\\
        &=
        \operatorname{Cov}_{a\sim\pi_{t-1}(\cdot\mid x)}
        \left(
        \rho_t(x,a),
        \delta_{t-1}(x,a)
        \right),
    \end{aligned}
    \label{eq:app_source_covariance}
\end{equation}
which proves Equation~\ref{eq:source_covariance}.
\end{proof}

\subsection{Proof of Lemma~\ref{lem:lag_representation}}
\label{app:lag_representation}

\begin{assumption}[Dynamics and Regularity]
\label{ass:lag_dynamics_regularity}
For the state $x$ under consideration, the state process $x_\tau$ under $\pi_t$, with $x_0=x$, is well defined for all $\tau\geq0$ and has a generator given by the policy evaluation operator
\begin{equation}
    \mathcal N^{\pi_t}[h](x)
    :=
    \mathbb E_{a\sim\pi_t(\cdot\mid x)}
    \left[
    \nabla h(x)^\top f(x,a)
    \right]
\end{equation}
for sufficiently smooth functions $h$. The value shift $\Delta_t$ is sufficiently smooth for this operator to apply, and the regularity conditions allow differentiation under the expectation and interchange of expectation and time integration on every finite time interval.
\end{assumption}

\begin{assumption}[Discounting and Vanishing Terminal Term]
\label{ass:lag_discount_terminal}
For the state $x$ under consideration, the discount rate is positive, and the expected discounted terminal value shift vanishes:
\begin{equation}
    \beta>0,
    \qquad
    \lim_{T\to\infty}
    \mathbb E_{\pi_t}
    \left[
    \left.e^{-\beta T}\Delta_t(x_T)\right|x_0=x
    \right]=0.
\end{equation}
Boundedness of $\Delta_t$ is sufficient for this condition, but is not required.
\end{assumption}

\begin{assumption}[Discounted Source Integrability]
\label{ass:lag_source_integrability}
For the state $x$ under consideration, the source term $g_t$ has a finite expected discounted absolute integral along the current-policy trajectory:
\begin{equation}
    \mathbb E_{\pi_t}
    \left[
    \left.
    \int_0^\infty
    e^{-\beta \tau}|g_t(x_\tau)|\,d\tau
    \right|
    x_0=x
    \right]
    <
    \infty.
    \label{eq:app_source_integrability}
\end{equation}
Since $\beta>0$, this condition holds when $g_t$ is bounded.
\end{assumption}

\begin{lemma}[Continuous-Time Performance Difference]
See Lemma~\ref{lem:lag_representation}.
\end{lemma}

\begin{proof}
Using the policy evaluation operator in Assumption~\ref{ass:lag_dynamics_regularity}, Equation~\ref{eq:lag_pde} gives
\begin{equation}
    \mathcal N^{\pi_t}[\Delta_t](x)
    -
    \beta\Delta_t(x)
    =
    -g_t(x).
    \label{eq:app_lag_operator}
\end{equation}
Consider the expected discounted value shift
\begin{equation}
    F(\tau)
    :=
    \mathbb E_{\pi_t}
    \left[
    \left.
    e^{-\beta \tau}\Delta_t(x_\tau)
    \right|
    x_0=x
    \right].
\end{equation}
Under Assumption~\ref{ass:lag_dynamics_regularity}, differentiating with respect to $\tau$ and using Equation~\ref{eq:app_lag_operator} gives
\begin{equation}
    \begin{aligned}
        \frac{dF(\tau)}{d\tau}
        &=
        \mathbb E_{\pi_t}
        \left[
        \left.
        e^{-\beta \tau}
        \left(
        \mathcal N^{\pi_t}[\Delta_t](x_\tau)
        -
        \beta\Delta_t(x_\tau)
        \right)
        \right|
        x_0=x
        \right]\\
        &=
        -
        \mathbb E_{\pi_t}
        \left[
        \left.
        e^{-\beta \tau}g_t(x_\tau)
        \right|
        x_0=x
        \right].
    \end{aligned}
\end{equation}
Integrating both sides from $0$ to $T$ and rearranging the terms yields
\begin{equation}
    \Delta_t(x)
    =
    \mathbb E_{\pi_t}
    \left[
    \left.
    \int_0^T
    e^{-\beta \tau}g_t(x_\tau)\,d\tau
    +
    e^{-\beta T}\Delta_t(x_T)
    \right|
    x_0=x
    \right].
    \label{eq:app_finite_time_representation}
\end{equation}
By Assumption~\ref{ass:lag_discount_terminal}, the terminal term satisfies
\begin{equation}
    \mathbb E_{\pi_t}
    \left[
    \left.
    e^{-\beta T}\Delta_t(x_T)
    \right|
    x_0=x
    \right]
    \longrightarrow
    0
    \qquad
    \text{as }T\to\infty.
\end{equation}
Moreover, Assumption~\ref{ass:lag_source_integrability} allows us to pass to the limit in the integral by the dominated convergence theorem. Taking $T\to\infty$ in Equation~\ref{eq:app_finite_time_representation}, we obtain
\begin{equation}
    \Delta_t(x)
    =
    \mathbb E_{\pi_t}
    \left[
    \left.
    \int_0^\infty
    e^{-\beta \tau}g_t(x_\tau)\,d\tau
    \right|
    x_0=x
    \right],
\end{equation}
which proves Equation~\ref{eq:lag_representation}.
\end{proof}

\subsection{Proof of Proposition~\ref{prop:value_shift_bound}}
\label{app:value_shift_bound}

\begin{proposition}[Magnitude Bound of Value Lag]
See Proposition~\ref{prop:value_shift_bound}.
\end{proposition}

\begin{proof}
We combine the local source-term estimate from Lemma~\ref{prop:policy_drift} with the trajectory representation in Lemma~\ref{lem:lag_representation}. Throughout this proof, we assume both lemmas hold at every state $x$. From Equation~\ref{eq:app_source_covariance}, the Cauchy--Schwarz inequality gives
\begin{equation}
    \begin{aligned}
        |g_t(x)|
        &=
        \left|
        \mathbb E_{a\sim\pi_{t-1}(\cdot\mid x)}
        \left[
        \left(\rho_t(x,a)-1\right)
        \delta_{t-1}(x,a)
        \right]
        \right|\\
        &\leq
        \sqrt{
        \mathbb E_{a\sim\pi_{t-1}(\cdot\mid x)}
        \left[
        \left(\rho_t(x,a)-1\right)^2
        \right]
        }
        \sqrt{
        \mathbb E_{a\sim\pi_{t-1}(\cdot\mid x)}
        \left[
        \delta_{t-1}(x,a)^2
        \right]
        }.
    \end{aligned}
    \label{eq:app_source_cauchy_schwarz}
\end{equation}
The first factor is determined by the $\chi^2$ divergence,
\begin{equation}
    \chi^2
    \left(
    \pi_t(\cdot\mid x)
    \|
    \pi_{t-1}(\cdot\mid x)
    \right)
    :=
    \mathbb E_{a\sim\pi_{t-1}(\cdot\mid x)}
    \left[
    \left(\rho_t(x,a)-1\right)^2
    \right].
\end{equation}
Meanwhile, the zero-mean identity in Equation~\ref{eq:app_residual_mean} implies
\begin{equation}
    \sqrt{
    \mathbb E_{a\sim\pi_{t-1}(\cdot\mid x)}
    \left[
    \delta_{t-1}(x,a)^2
    \right]
    }
    =
    \operatorname{Std}_{a\sim\pi_{t-1}(\cdot\mid x)}
    \left[
    \delta_{t-1}(x,a)
    \right].
\end{equation}
Substituting these identities into Equation~\ref{eq:app_source_cauchy_schwarz} gives
\begin{equation}
    |g_t(x)|
    \leq
    \operatorname{Std}_{a\sim\pi_{t-1}(\cdot\mid x)}
    \left[
    \delta_{t-1}(x,a)
    \right]
    \sqrt{
    \chi^2
    \left(
    \pi_t(\cdot\mid x)
    \|
    \pi_{t-1}(\cdot\mid x)
    \right)
    }.
    \label{eq:app_local_source_bound}
\end{equation}
If the supremum of the right-hand side over $x$ is infinite, the claimed bound is immediate. Otherwise, $g_t$ is bounded. Using Lemma~\ref{lem:lag_representation}, we then obtain
\begin{equation}
    \begin{aligned}
    |\Delta_t(x)|
    &\leq
    \mathbb E_{\pi_t}
    \left[
    \left.
    \int_0^\infty
    e^{-\beta \tau}|g_t(x_\tau)|\,d\tau
    \right|
    x_0=x
    \right]\\
    &\leq
    \|g_t\|_\infty
    \int_0^\infty e^{-\beta \tau}\,d\tau
    =
    \frac{1}{\beta}\|g_t\|_\infty.
    \end{aligned}
\end{equation}
Taking the supremum over $x$ and applying Equation~\ref{eq:app_local_source_bound} yields
\begin{equation}
    \|\Delta_t\|_\infty
    \leq
    \frac{1}{\beta}
    \sup_x
    \left\{
    \operatorname{Std}_{a\sim\pi_{t-1}(\cdot\mid x)}
    \left[
    \delta_{t-1}(x,a)
    \right]
    \sqrt{
    \chi^2
    \left(
    \pi_t(\cdot\mid x)
    \|
    \pi_{t-1}(\cdot\mid x)
    \right)
    }
    \right\},
\end{equation}
which proves Equation~\ref{eq:value_shift_bound}.
\end{proof}

\subsection{Proof of Proposition~\ref{prop:gradient_bound}}
\label{app:gradient_bound}

All vector norms are Euclidean, and matrix norms are the induced operator norms.

\begin{assumption}[Differentiable Flow and Uniform Growth Bound]
\label{ass:lag_flow_growth}
The current-policy dynamics $\dot{x}=f_{\pi_t}(x)$, where $f_{\pi_t}(x)=\mathbb E_{a\sim\pi_t(\cdot\mid x)}[f(x,a)]$, admit a global flow $\Phi_\tau(x)$ that is continuously differentiable with respect to the initial state $x$. There exists a constant $\lambda<\beta$ such that
\begin{equation}
    \|D_x\Phi_\tau(x)\|\le e^{\lambda\tau},
    \qquad
    \text{for all }x\in\mathcal X\text{ and }\tau\ge0.
\end{equation}
\end{assumption}

\begin{assumption}[Differentiable Source and Bounded Gradient]
\label{ass:lag_source_gradient}
The source term $g_t$ is continuously differentiable with respect to the state and has a bounded gradient:
\begin{equation}
    g_t\in C^1(\mathcal X),
    \qquad
    \|\nabla g_t\|_\infty<\infty.
\end{equation}
\end{assumption}

\begin{proposition}[Gradient Bound of Value Lag]
See Proposition~\ref{prop:gradient_bound}.
\end{proposition}

\begin{proof}
Under the first-order evaluation operator in Equation~\ref{eq:policy_evaluation} and the flow in Assumption~\ref{ass:lag_flow_growth}, Lemma~\ref{lem:lag_representation} gives the characteristic representation
\begin{equation}
    \Delta_t(x)=\int_0^\infty e^{-\beta \tau}g_t(\Phi_\tau(x))\,d\tau,
    \qquad
    J_\tau(x):=D\Phi_\tau(x).
\end{equation}
By Assumptions~\ref{ass:lag_flow_growth} and~\ref{ass:lag_source_gradient}, the differentiated integrand is bounded uniformly by $e^{-(\beta-\lambda)\tau}\|\nabla g_t\|_\infty$. Since $\beta>\lambda$, this majorant is integrable, allowing differentiation under the integral:
\begin{equation}
    \nabla\Delta_t(x)=
    \int_0^\infty e^{-\beta \tau}
    J_\tau(x)^\top\nabla g_t(\Phi_\tau(x))\,d\tau.
\end{equation}
Consequently,
\begin{equation}
    \|\nabla\Delta_t\|_\infty
    \le
    \|\nabla g_t\|_\infty
    \int_0^\infty e^{-(\beta-\lambda)\tau}\,d\tau
    =
    \frac{\|\nabla g_t\|_\infty}{\beta-\lambda}.
\end{equation}

For sufficient regularity, write $r_\pi(x)=\mathbb{E}_{a\sim\pi(\cdot\mid x)}r(x,a)$, $b_t=f_{\pi_t}-f_{\pi_{t-1}}$, and $q_t=r_{\pi_t}-r_{\pi_{t-1}}$. The old policy evaluation equation yields
\begin{align}
        g_t
        &=q_t+(\nabla V^{\pi_{t-1}})^\top b_t,\\
        \nabla g_t
        &=\nabla q_t+(Db_t)^\top\nabla V^{\pi_{t-1}}
        +\nabla^2 V^{\pi_{t-1}}b_t.
\end{align}
Thus, $V^{\pi_{t-1}}\in C^2$ and $r_\pi,f_\pi\in C^1$ for both policies suffice for the continuous differentiability of $g_t$. The boundedness of its gradient is separately required by Assumption~\ref{ass:lag_source_gradient}.

The assumptions of Lemma~\ref{lem:lag_representation} ensure discounted source integrability and the terminal condition, allowing $g_t$ to be unbounded. Here $\lambda$ denotes a uniform flow-growth bound, a stronger condition than an asymptotic Lyapunov exponent. When $\beta\le\lambda$, the value bound continues to hold for bounded $g_t$, while the gradient bound becomes vacuous.
\end{proof}

\section{Implications of Value Lag for Advantage Estimation}
\label{app:lag_implications}

We examine how policy-induced value lag enters the feedback used by PPO. Following Section~\ref{sec:anal}, assume that the frozen critic exactly represents $V^{\pi_{t-1}}$, and compare the TD quantities obtained from the old and current value functions on the same rollout. For an observed transition $(x_s,a_s,R_s,x'_s)$, define the one-step TD residual evaluated using a value function $U$ as $d_s[U]:=R_s+\gamma U(x'_s)-U(x_s)$. Then
\begin{equation}
    d_s[V^{\pi_{t-1}}]-d_s[V^{\pi_t}]
    =
    \Delta_t(x_s)-\gamma\Delta_t(x'_s).
    \label{eq:app_td_shift}
\end{equation}
This identity holds transition by transition. On the same trajectory, the difference between the corresponding GAE estimates is the discounted, trace-weighted sum of these TD differences. Thus, policy-induced value lag changes the advantage feedback to the actor network even when the critic perfectly fits the old policy.

PPO importance ratios reweight the supplied advantage estimates without updating the values used for bootstrapping. Thus, even when policy ratios remain close to one, the critic may provide inaccurate value feedback for the updated policy. To see this formally, let $\hat A_s^{\mathrm{old}}$ and $\hat A_s^{\mathrm{new}}$ denote the GAE estimates computed using $V^{\pi_{t-1}}$ and $V^{\pi_t}$, respectively. When the importance ratio $\rho_s$ lies within PPO's clipping range, the difference between the corresponding surrogate terms is
\begin{equation}
    \rho_s(\hat A_s^{\mathrm{old}}-\hat A_s^{\mathrm{new}}).
\end{equation}
Since $\rho_s>0$, IS merely rescales any nonzero discrepancy in the advantage estimates without eliminating it, while leaving the underlying value lag $\Delta_t$ unchanged. Furthermore, when a policy update increases the probability of an action, its importance ratio satisfies $\rho_s>1$. Let $e_s=\hat A_s^{\mathrm{old}}-\hat A_s^{\mathrm{new}}$ denote the discrepancy between the advantages computed using the old and current value functions. Within PPO's clipping range, the corresponding surrogate terms differ by $\rho_s e_s$, whose magnitude exceeds $|e_s|$ whenever $e_s\neq 0$. Thus, IS can amplify existing discrepancies in advantage feedback for actions favored by the updated policy, while leaving the underlying value lag uncorrected.

Proposition~\ref{prop:value_shift_bound} shows how long horizons, large action-wise residual dispersion, and substantial policy changes amplify the bound on this discrepancy. This motivates tracking value functions across successive policies.~\citet{gaur2024closing} and~\citet{wang2025improving} further show the importance of accurate value estimates for policy-gradient performance, providing sufficient motivation to address this lag. For the PDE residual, gradient lag additionally changes relative residuals across actions through $-\nabla\Delta_t(x)^\top[f(x,a)-f(x,a')]$. Proposition~\ref{prop:gradient_bound} therefore connects closed-loop sensitivity to the action-dependent evaluation feedback used by ISPO. These observations motivate correcting the critic toward the updated policy and then refreshing the advantage estimates.

\section{Approximation and Variance Analysis}
\label{app:is_variance}

We quantify the error from propagating corrections along behavior trajectories and the sampling variance of the resulting estimator. Fix the policy pair $(\pi_{t-1},\pi_t)$ and the reference critic, assume absolute continuity as in Assumption~\ref{ass:policy_absolute_continuity} at every visited state, and consider estimators without ratio clipping. Fix a starting step $s$ and let $H=M-s\ge1$ be the number of remaining transitions, where $M$ is the terminal step index in Equation~\ref{eq:method_shift}. The time step is $\bar{s}>0$, with $\gamma=e^{-\beta\bar{s}}\in(0,1)$.

\textbf{Error from local trajectory correction.}
For $0\le l<H$, write $\rho_{s+l}:=\rho_t(x_{s+l},a_{s+l})=\pi_t(a_{s+l}\mid x_{s+l})/\pi_{t-1}(a_{s+l}\mid x_{s+l})$, $Z_l=(\rho_{s+l}-1)\widehat{\delta}_{t-1,s+l}$, and $W_{s:l}=\prod_{j=0}^{l}\rho_{s+j}$, with $W_{s:-1}=1$. Here $l$ is an offset from the fixed starting step $s$, and $\widehat{\delta}_{t-1,s+l}$ is the residual in Equation~\ref{eq:method_residual}. Denote the full trajectory correction by $\widehat{\Delta}^{\mathrm{full}}_s$ and the local correction without clipping by $\widehat{\Delta}^{\mathrm{loc}}_s$:
\begin{align}
    \widehat{\Delta}^{\mathrm{full}}_s
    &=\bar{s}\sum_{l=0}^{H-1}\gamma^l W_{s:l-1}Z_l,
    \label{eq:full_shift_is}\\
    \widehat{\Delta}^{\mathrm{loc}}_s
    &=\bar{s}\sum_{l=0}^{H-1}\gamma^l Z_l.
    \label{eq:ispo_shift_unrolled}
\end{align}
The local estimator is the unrolled form of Equation~\ref{eq:method_shift} without ratio clipping, while the superscript $\mathrm{loc}$ distinguishes it from the clipped estimator $\widehat{\Delta}_s$ used in the method. With exact local residuals, $W_{s:l-1}$ corrects the distribution of the state at which each source contribution is evaluated.

Assume uniformly that $|\rho_t(x,a)-1|\le\eta_\rho$ with $0\le\eta_\rho<1$, and $|\widehat{\delta}_{t-1,s+l}|\le C_\delta$, with $C_\delta$ independent of $\eta_\rho$. Since $|W_{s:l-1}-1|\le l\eta_\rho(1+\eta_\rho)^{l-1}$ for $l\ge1$, subtracting the two estimators gives
\begin{equation}
    \left|
    \widehat{\Delta}^{\mathrm{full}}_s-\widehat{\Delta}^{\mathrm{loc}}_s
    \right|
    \le
    \bar{s}C_\delta\eta_\rho^2
    \sum_{l=1}^{H-1}l\gamma^l(1+\eta_\rho)^{l-1}
    =\mathcal O(\eta_\rho^2).
    \label{eq:discrete_second_order}
\end{equation}
The order holds for fixed $H$, $\gamma$, and $\bar{s}$, and the same bound applies to the difference in expected corrections conditional on $ x_s$ under $\pi_{t-1}$. The explicit sum quantifies how the approximation error depends on the rollout horizon.

\textbf{Effect of closed-loop expansion.}
A continuous-time counterpart further identifies the dynamical factor in this error. Under the conditions of Proposition~\ref{prop:gradient_bound}, assume a global old-policy flow $\Psi_\tau$ satisfying $\dot{\Psi}_\tau(x)=f_{\pi_{t-1}}(\Psi_\tau(x))$ and $\Psi_0(x)=x$, where $f_\pi(x)=\mathbb E_{a\sim\pi(\cdot\mid x)}[f(x,a)]$. Let $b_t=f_{\pi_t}-f_{\pi_{t-1}}$ be bounded. The time variable $\tau$ is continuous, and $\lambda$ bounds the current-policy flow $\Phi_\tau$ as in Assumption~\ref{ass:lag_flow_growth}. For each initial state $x$, also assume
\begin{equation}
    \int_0^\infty e^{-\beta\tau}|g_t(\Psi_\tau(x))|\,d\tau<\infty,
    \qquad
    \lim_{T\to\infty}e^{-\beta T}\Delta_t(\Psi_T(x))=0.
\end{equation}
These conditions concern the old-policy flow, while the corresponding conditions in Lemma~\ref{lem:lag_representation} concern the current policy. Define $\widetilde{\Delta}_t(x)=\int_0^\infty e^{-\beta\tau}g_t(\Psi_\tau(x))\,d\tau$ as the population correction along the old-policy flow. Integrating $\beta\Delta_t-\nabla\Delta_t^\top f_{\pi_{t-1}} =g_t+\nabla\Delta_t^\top b_t$ along $\Psi_\tau$ yields
\begin{equation}
    \Delta_t(x)-\widetilde{\Delta}_t(x)
    =
    \int_0^\infty e^{-\beta\tau}
    b_t(\Psi_\tau(x))^\top
    \nabla\Delta_t(\Psi_\tau(x))\,d\tau.
    \label{eq:continuous_propagation_error}
\end{equation}
For a smooth policy update of size $\eta_{\mathrm{pol}}$, suppose $\|b_t\|_\infty\le B\eta_{\mathrm{pol}}$ and $\|\nabla g_t\|_\infty\le G\eta_{\mathrm{pol}}$, with $B,G$ independent of $\eta_{\mathrm{pol}}$. Here $\eta_{\mathrm{pol}}$ is the perturbation scale, distinct from the ratio-deviation bound $\eta_\rho$ and the critic learning rate $\eta_\phi$. Proposition~\ref{prop:gradient_bound} then gives
\begin{equation}
    \|\Delta_t-\widetilde{\Delta}_t\|_\infty
    \le
    \frac{\|b_t\|_\infty\|\nabla g_t\|_\infty}
    {\beta(\beta-\lambda)}
    \le
    \frac{BG}{\beta(\beta-\lambda)}\eta_{\mathrm{pol}}^2.
    \label{eq:continuous_second_order}
\end{equation}
For fixed $\beta>0$ and a gap $\beta-\lambda$ bounded away from zero, the error remains second order. The factor $1/(\beta-\lambda)$ quantifies how the closed-loop expansion amplifies its coefficient. This complements the local policy approximations of~\citet{kakade2002approximately} and~\citet{pmlr-v119-tang20d} by making the dependence on the dynamics explicit. While~\citet{pmlr-v119-tang20d} formulate policy expansions using $Q$-values or advantages, ISPO directly constructs the value-shift correction from transition-based policy-evaluation PDE residuals and uses it to update the PPO critic target after each actor update.

\textbf{Sampling variance.}
Retain the residual bound $C_\delta$. All moments below are under $\pi_{t-1}$. Let $\mathcal F_{s+j}$ denote the history through state $x_{s+j}$, before sampling $a_{s+j}$; it includes the starting state $x_s$. Assume $\mathbb E_{\pi_{t-1}}[\rho_{s+j}^2\mid\mathcal F_{s+j}]\le\kappa$ uniformly, with $\kappa\ge1$. Repeated conditioning and $\mathbb E_{\pi_{t-1}}[\rho_{s+j}\mid\mathcal F_{s+j}]=1$ give
\begin{equation}
    \mathbb E_{\pi_{t-1}}[W_{s:l}^2\mid x_s]\le\kappa^{l+1},
    \qquad
    \mathbb E_{\pi_{t-1}}[Z_l^2\mid x_s]\le C_\delta^2(\kappa-1).
    \label{eq:ratio_moment_bounds}
\end{equation}
Applying Cauchy--Schwarz to the cross terms in the squared local correction without clipping yields
\begin{equation}
    \operatorname{Var}_{\pi_{t-1}}(\widehat{\Delta}^{\mathrm{loc}}_s\mid x_s)
    \le
    \mathbb E_{\pi_{t-1}}[(\widehat{\Delta}^{\mathrm{loc}}_s)^2\mid x_s]
    \le
    \bar{s}^{\,2}C_\delta^2(\kappa-1)
    \left(\frac{1-\gamma^H}{1-\gamma}\right)^2.
    \label{eq:ispo_variance_bound}
\end{equation}
This bound allows dependence across time steps. It depends on the local ratio of the second moment and the discounted horizon, without the cumulative-weight factor $\kappa^{l+1}$. For uniformly bounded residuals, the variance bound vanishes as $\kappa$ approaches one.

\section{Experimental Setup}
\label{app:set}
\subsection{Mechanism Verification}
\label{app:set_mec}

We derive the analytical value function used in Section~\ref{sec:mec1}. Consider the scalar dynamics and reward
\begin{equation}
    f(x,a)=-x+a,
    \qquad
    r(x,a)=-(x^2+a^2),
\end{equation}
under the Gaussian policy
\begin{equation}
    \pi_{k,v}(a\mid x)=\mathcal N(kx,v).
\end{equation}
Therefore,
\begin{equation}
    \mathbb E[a\mid x]=kx,
    \qquad
    \mathbb E[a^2\mid x]=k^2x^2+v.
\end{equation}
Substituting these quantities into the policy evaluation PDE in Equation~\ref{eq:policy_evaluation} gives
\begin{equation}
    \beta V^{k,v}(x)
    =
    -(1+k^2)x^2-v
    +
    (k-1)x\frac{dV^{k,v}(x)}{dx}.
\end{equation}

Since both the dynamics and reward are linear--quadratic, we seek a quadratic value function
\begin{equation}
    V^{k,v}(x)=-P x^2-C,
\end{equation}
where $P$ and $C$ are constants. Then
\begin{equation}
    \frac{dV^{k,v}(x)}{dx}=-2Px.
\end{equation}
Substituting this expression into the evaluation equation yields
\begin{equation}
    -\beta P x^2-\beta C
    =
    -(1+k^2)x^2-v
    -2P(k-1)x^2.
\end{equation}
Matching the coefficients of $x^2$ and the constant terms gives
\begin{equation}
    P=\frac{1+k^2}{\beta+2-2k},
    \qquad
    C=\frac{v}{\beta}.
\end{equation}
Hence,
\begin{equation}
    V^{k,v}(x)
    =
    -\frac{(1+k^2)x^2}{\beta+2-2k}
    -\frac{v}{\beta},
\end{equation}
which gives Equation~\ref{eq:mec}. The discounted value is finite provided $\beta+2-2k>0$, which holds for all parameter settings used in our experiments.

\subsection{Main Experiment: MuJoCo}
\label{app:set_main}

Table~\ref{tab:mujoco_hyperparameters} summarizes all hyperparameters used in our MuJoCo experiments. Unless otherwise specified, we use the same hyperparameters across all environments and baselines to ensure a fair comparison. We follow Gymnasium's default reward specifications and termination criteria across all tasks. We train each method using $5$ independent random seeds and report the mean return and one standard deviation across seeds. The results in Table~\ref{tab:results} are computed using the final checkpoint.

\begin{table}[ht]
    \caption{Hyperparameters used in the MuJoCo experiments.}
    \label{tab:mujoco_hyperparameters}
    \centering
    \begin{tabular}{l|c}
        \toprule
        \textbf{Hyperparameter} & \textbf{Value} \\
        
        \midrule
        Rollout length & $2{,}048$ \\
        Minibatch size & $256$ \\

        \midrule
        Actor hidden layers & $[64,64]$ \\
        Critic hidden layers & $[64,64]$ \\
        Activation function & \texttt{Tanh} \\
        
        \midrule
        Discount factor $\gamma$ & $0.99$ \\
        GAE parameter $\lambda$ & $0.95$ \\
        PPO clip coefficient $\epsilon$ & $0.2$ \\
        Actor learning rate & $3\times10^{-4}$ \\
        Critic learning rate & $1\times10^{-3}$ \\
        PPO epochs $K$ & $10$ \\

        \midrule
        Evaluation interval & $20{,}000$ steps \\
        Evaluation episodes & $10$ \\
        Number of random seeds & $5$ \\
        \bottomrule
    \end{tabular}
\end{table}

We train for a total of $3 \times 10^6$ environment steps on \texttt{HalfCheetah}, \texttt{Hopper}, \texttt{Walker2D} and \texttt{Ant}, and for $1 \times 10^6$ environment steps for the remaining environments. For baseline-specific hyperparameters, we adopt the configurations recommended in their original papers. Moreover, a core claim of the VPG-repeat-50 baseline is that VPG achieves performance competitive with PPO when paired with multi-step critic updates~\citep {wang2025improving}. We therefore follow the author-recommended setup by applying 50 separate full-batch critic updates, rather than using the configuration listed in Table~\ref{tab:mujoco_hyperparameters}. For ISPO, Table~\ref {tab:mujoco_alpha} shows the correction scales $\alpha$ and ratio-clipping threshold $\epsilon_v$ we used in each environment. These parameters are unique to ISPO and are therefore not shared with other methods.

We use the same experimental configuration for the ablation studies in Section~\ref{sec:abl} as for the main experiments, including all hyperparameters and random seeds, and keep the environmental steps at $1\times 10^6$. However, since the ablation studies are conducted independently on a different computing platform, some results may differ slightly from those reported in Figure~\ref{fig:rst}.

\begin{table}[ht]
    \caption{$\alpha$ and $\epsilon_v$ used in the MuJoCo experiments.}
    \label{tab:mujoco_alpha}
    \centering
    \begin{tabular}{l|cc}
        \toprule
        \textbf{Environment} & $\mathbf{\alpha}$ & $\mathbf{\epsilon_v}$\\
        \midrule
        HalfCheetah & $0.50$ & $0.2$ \\
        Swimmer & $3.00$ & $0.2$ \\
        Hopper & $1.00$ & $0.2$ \\
        Walker2D & $1.00$ & $0.2$ \\
        Ant & $0.25$ & $0.2$ \\
        Reacher & $1.00$ & $0.2$ \\
        \bottomrule
    \end{tabular}
\end{table}

\subsection{Main Experiment: Embodied Manipulation}
\label{app:set_main_}
Current robotic policy architectures in academia generally fall into two categories~\citep{zhong2025survey}. The first directly adopts the native autoregressive Transformer paradigm of LLMs~\citep{Brohan-RSS-23,pmlr-v229-zitkovich23a,pmlr-v270-kim25c}, formatting robot actions into reserved special tokens. This discrete tokenization scheme inherently decouples the model from continuous robot action spaces. The second category employs a representation backbone coupled with a dedicated action head~\citep{BlackK-RSS-25,pmlr-v305-black25a,bjorck2025gr00t}, structurally ensuring temporal alignment. We select GR00T N1.5 as our foundation model because it has a clean architecture in the second paradigm and demonstrated reliability across diverse open-source benchmarks.

GR00T N1.5~\citep{bjorck2025gr00t} is a cross-embodiment VLA model from NVIDIA's open-source GR00T family, retaining N1's core architecture while upgrading its vision-language model~\citep{NEURIPS2025_833295cb}. Trained on mixed datasets that incorporate synthetic data, N1.5 is reported by NVIDIA to deliver superior performance, though these architectural modifications inevitably increase post-training complexity. We emphasize that a central challenge is coupling diffusion-based mechanisms with reinforcement learning. We believe that topics concerning diffusion and reinforcement learning touch on several entirely new research areas and can even guide future work. Training this policy needs high computational costs. Thus, we employed $8\times$ NVIDIA H200 GPUs. Following the experimental parameters detailed in Table~\ref{tab:gr00t_hyperparameters}, a full 800-epoch training run for one LIBERO suite took approximately 171 hours on eight H200 GPUs.

\begin{table*}[ht]
    \centering
    \caption{Training and evaluation settings for GR00T N1.5 on the four LIBERO suites.}
    \label{tab:gr00t_hyperparameters}
    \begin{tabular}{l|cccc}
        \toprule
        \textbf{Setting} & Spatial & Object & Goal & Long \\
        \midrule
        Train epochs         & 800 & 800 & 800 & 800 \\
        Batch size           & 1024 & 1024 & 1024 & 1024 \\
        Update epochs        & 4 & 1 & 1 & 1 \\
        Actor lr             & $5\times10^{-6}$ & $2\times10^{-5}$
                             & $2\times10^{-5}$ & $2\times10^{-5}$ \\
        Value lr             & $1\times10^{-4}$ & $2\times10^{-5}$
                             & $2\times10^{-5}$ & $2\times10^{-5}$ \\
        \midrule
        Interaction steps    & 240 & 240 & 320 & 480 \\
        Parallel environments & 64 & 64 & 64 & 64 \\
        Rollout epochs       & 8 & 8 & 8 & 8 \\
        \midrule
        Action chunk $C$     & 5 & 5 & 5 & 10 \\
        Denoise steps        & 4 & 4 & 4 & 4 \\
        Noise level $\sigma$ & 0.3 & 0.3 & 0.3 & 0.3 \\
        \midrule
        Evaluation episodes per task & 100 & 100 & 100 & 100 \\
        \bottomrule
    \end{tabular}
\end{table*}

We use the GR00T N1.5 PPO critic from RLinf, which concatenates the 2048-dimensional vision-language features and the 1536-dimensional robot proprioceptive features from the current observation and feeds them into the value head. The vision-language features are obtained by encoding the camera images and task instruction and then averaging over the token dimension. The proprioceptive features are obtained by using the state encoder to encode the end-effector position, orientation, and gripper state, and then flattening its output.

In Equation~\ref{eq:method_residual}, we hold the current vision-language features fixed and compute the partial derivative of the reference critic only with respect to the proprioceptive features $z_s$ before execution of the action chunk. We use the same state encoder to process the proprioceptive observation after execution of the action chunk, obtain the next-step proprioceptive features $z'_s$, and approximate the dynamics of the proprioceptive features using the forward difference $(z'_s-z_s)/\bar{s}$, where $\bar{s}$ is the time interval corresponding to the action chunk. Thus, both the state gradient and the finite-difference approximation of the dynamics in Equation~\ref{eq:method_residual} are computed in the same 1536-dimensional proprioceptive feature space.

\section{Additional Experiments and Results}
\label{app:addex}

\subsection{Runtime Comparison}
\label{app:runtime}

We compare ISPO and PPO on \texttt{HalfCheetah}, running each method once in the same environment with one PyTorch thread. Both methods use the same setup as the main experiment. Timings include rollout collection and all training updates, but exclude initialization, evaluation, and logging. We also apply several engineering optimizations to ISPO-specific operations to reduce incremental overhead, including skipping the unused GAE refresh after the final actor epoch and performing the value-shift recursion in NumPy on the CPU to reduce GPU kernel-launch overhead. These operations minimize the computational overhead introduced by ISPO while keeping the baseline PPO cost unchanged, ensuring a fair comparison.

\begin{table}[ht]
    \centering
    \caption{Runtime on \texttt{HalfCheetah}.}
    \label{tab:runtime}
    \begin{tabular}{l|ccc}
        \toprule
        \textbf{Component} & PPO (s) & ISPO (s) & Ratio \\
        \midrule
        Rollout collection & 84.21 & 79.63 & 0.95$\times$ \\
        Training updates & 42.89 & 51.71 & 1.21$\times$ \\
        Total & 127.10 & 131.34 & 1.03$\times$ \\
        \bottomrule
    \end{tabular}
\end{table}

As shown in Table~\ref{tab:runtime}, ISPO increases total training time by $3.3\%$ in this run. The additional cost lies in the update stage, which includes state-gradient computation, value-target correction, and GAE refresh. These results describe fixed-budget runtime for this implementation.

\subsection{Comparison with TD Residual}
\label{app:td_residual}

Regarding our formulated PDE residual term, a natural question arises: can one directly employ TD to approximate Equation~\ref{eq:method_residual}? The PDE residual directly follows the value-shift analysis and uses the local value gradient to capture how actions affect value evolution. Compared with the finite-step TD residual, this local linearization may reduce sensitivity to inaccurate critic curvature, provided that the local gradient is reliable. We therefore compare the PDE residual in Equation~\ref{eq:method_residual} with its TD counterpart on \texttt{HalfCheetah}. Specifically, we construct an ISPO variant, denoted as ISPO-TD, by replacing the local residual with
\begin{equation}
    \widehat{\delta}^{\mathrm{TD}}_{t-1,s}
    =
    \frac{
        R_s + \gamma V_{\phi_{\mathrm{old}}}(x'_s)
        - V_{\phi_{\mathrm{old}}}(x_s)
    }{\bar{s}}.
    \label{eq:td_residual}
\end{equation}
The factor $1/\bar{s}$ matches the scale of Equation~\ref{eq:method_residual}. Both variants use the same frozen reference critic $V_{\phi_{\mathrm{old}}}$, importance-ratio clipping, value-shift recursion, corrected critic objective, and GAE refresh. Thus, this comparison isolates the choice of local residual. Both methods use an identical setup as the main experiment in Appendix~\ref{app:set_main}, with $1\times10^6$ environment steps, $\alpha=0.5$, and $\epsilon_v=0.2$. We use the same $5$ random seeds and report the mean return and one standard deviation across seeds at the final checkpoint.

\begin{table}[ht]
    \centering
    \caption{Comparison of local residuals on \texttt{HalfCheetah}.}
    \label{tab:td_residual}
    \begin{tabular}{l|c}
        \toprule
        \textbf{Method} & \textbf{Return} (Mean $\pm$ 1 Std.) \\
        \midrule
        ISPO-TD     & 1987 $\pm$ 617 \\
        ISPO-PDE    & 2121 $\pm$ 523 \\
        \bottomrule
    \end{tabular}
\end{table}

As shown in Table~\ref{tab:td_residual}, ISPO-PDE achieves a higher mean return than ISPO-TD on \texttt{HalfCheetah} ($2121 \pm 523$ vs.\ $1987 \pm 617$), with a relative improvement of $6.7\%$ and lower variability across seeds. These results suggest a modest empirical advantage of the PDE residual in this setting.

\subsection{Importance-Ratio Clipping Frequency}
\label{app:clipping_frequency}

The theoretical analysis in Lemma~\ref{prop:policy_drift} and Appendix~\ref{app:is_variance} uses the unclipped importance ratio $\rho_s$, for which the zero-mean property $\mathbb{E}_{a_s \sim \pi_{t-1}(\cdot \mid x_s)} [\rho_s - 1] = 0$ holds exactly. In practice, Equation~\ref{eq:method_source} introduces importance-ratio clipping as a safeguard for numerical stability, preventing extreme importance ratios from producing excessively large value corrections that may destabilize training. Although clipping may introduce bias by violating the zero-mean property, it provides a practical trade-off between bias and variance. To examine how frequently clipping is triggered in practice, we measure the proportion of importance ratios $\rho_s$ falling outside the interval $[1-\epsilon_v, 1+\epsilon_v]$ during training across all six MuJoCo environments, using the same experimental setup as in Appendix~\ref{app:set_main}.

\begin{table}[ht]
    \centering
    \caption{Importance-ratio clipping frequency of ISPO across
    six MuJoCo environments.}
    \label{tab:clipping_frequency}
    \begin{tabular}{l|c}
        \toprule
        \textbf{Environment} & \textbf{Clipping Frequency} (\%) \\
        \midrule
        HalfCheetah & 11.74 \\
        Swimmer     & 3.15  \\
        Hopper      & 8.28  \\
        Walker2D    & 9.14  \\
        Ant         & 6.23  \\
        Reacher     & 7.39  \\
        \bottomrule
    \end{tabular}
\end{table}

As shown in Table~\ref{tab:clipping_frequency}, the clipping frequency ranges from $3.15\%$ to $11.74\%$ across the six environments. Thus, ISPO retains the original importance ratio in at least $88.26\%$ of cases in every environment. These results indicate that clipping affects only a small fraction of the evaluated importance ratios, limiting its contribution to the value correction while leaving most ratios unchanged.

\end{document}